\documentclass{article}
\usepackage[T1]{fontenc}

\PassOptionsToPackage{table}{xcolor}

\usepackage{microtype}
\usepackage{graphicx}
\usepackage{subfigure}
\usepackage{booktabs}
\usepackage{enumitem}
\usepackage{hyperref}
\usepackage{url}
\usepackage{amsfonts,amssymb,amsmath,amsthm}

\newtheorem{theorem}{Theorem}[section]

\newtheorem{proposition}[theorem]{Proposition}

\theoremstyle{definition}

\newtheorem{assumption}[theorem]{Assumption}
\theoremstyle{remark}
\newtheorem{remark}[theorem]{Remark}

\usepackage{algorithm}
\usepackage{algorithmic}
\usepackage{natbib}
\usepackage{rotating}  

\usepackage[accepted]{icml2025}
\hypersetup{pdfsubject={ICML 2026 Workshop on Hypothesis Testing}}

\definecolor{gold}{HTML}{FFD700}
\definecolor{silver}{HTML}{C0C0C0}
\definecolor{bronze}{HTML}{CD7F32}

\newcommand{\best}[1]{{\color{red}\textbf{#1}}}
\newcommand{\second}[1]{{\color{blue}#1}}

\icmltitlerunning{SPOTFM}

\begin{document}

\twocolumn[
\icmltitle{SPOT-FM: A Zero-Shot Hypothesis Test for Tabular Anomalies\\
via In-Context Synthetic Contrasts}

\icmlsetsymbol{equal}{*}

  \begin{icmlauthorlist}
 
    \icmlauthor{Mayank Jauhari}{amzin}
    \icmlauthor{Amir Raza}{amzin}
    \icmlauthor{ Abishek Sankararaman}{awsus}
    \icmlauthor{Anurag Tripathi}{amzin}
    \icmlauthor{Vipul Joshi}{amzin}
    \icmlauthor{Vikash Sharma}{amzin}
    \icmlauthor{Boris N. Oreshkin}{amzus}
  \end{icmlauthorlist}

  \icmlaffiliation{amzin}{Amazon, India}
  \icmlaffiliation{amzus}{Amazon, USA}
  \icmlaffiliation{awsus}{AWS, USA}

\icmlcorrespondingauthor{Mayank Jauhari}{jauharim@amazon.com}

\icmlkeywords{hypothesis testing, anomaly detection, foundation model, tabular data, zero-shot, conformal calibration, in-context learning}

\vskip 0.3in
]

\printAffiliationsAndNotice{}

\begin{abstract}
We formulate zero-shot tabular anomaly detection as a composite
hypothesis test. $H_0$ states that a fresh query row is drawn from a
reference distribution. The alternative is defined by a sampler law.
We present \textsc{SPOT-FM}, whose frozen Tab2D predictions serve as
a learned, data-adaptive test statistic, instantiated from a user-supplied
reference set with no per-dataset training. The test's alternative
hypothesis is constructed via \emph{minimal-subset perturbation} of a
fresh inlier row. We prove a data-dependent lower bound on the
probability that a uniform-sampler contrast exits the empirical quantile
box (Thm.~\ref{thm:power}), establish invariance of the test statistic
under permutations of the constructed labeled support
(Thm.~\ref{thm:exch}), and decompose deployment risk into pre-training
risk, task shift, and a signed sampler-label residual
(Prop.~\ref{thm:risk}). Inference averages predictions over $216$
configurations. A split-conformal rank against held-out inliers controls
the per-query false-positive rate when those inliers and the null query
are exchangeable given the fixed support.
On 17 tabular benchmarks \textsc{SPOT-FM} obtains $0.912$ average
AUC-ROC and $0.735$ AUC-PR. Its scores exceed the reported
\textsc{FoMo-0D} values~\citep{shen2024fomo0d}
on $12{/}17$ datasets on each metric, with higher mean AUC-ROC
and lower mean AUC-PR.
\end{abstract}

\section{Introduction}
\label{sec:intro}

Deciding whether a tabular row is anomalous is a composite
hypothesis test. Under $H_0$, the row is drawn from the user's
reference distribution $P_0$. Under $H_1$, the row is drawn from a
sampler-induced departure from $P_0$ (\S\ref{sec:method-testing}).
Classical tabular AD refits a new test
per dataset: a new detector, with its own HPO, for every
deployment. We instead ask whether a \emph{frozen, zero-shot
test} can work across tabular distributions it has never seen.

TabPFN~\citep{hollmann2023tabpfn} showed that a single transformer
pre-trained on synthetic tasks can classify new tabular datasets
zero-shot, via in-context learning.
FoMo-0D~\citep{shen2024fomo0d} extends this to AD with an
alternative based on covariance-inflated Gaussian-mixture samples.
It inflates the variances on a random subset of dimensions.
Our minimal-subset sampler edits an observed inlier row,
preserving inter-feature structure among the coordinates it copies.

\begin{figure*}[!t]
  \centering
  \subfigure[\textbf{Accuracy vs.\ fit time.} \textsc{SPOT-FM}
  obtains $0.912$ average AUC-ROC on 17 tabular datasets
  with \emph{no per-dataset training}, below KPCA ($0.920$) and KDE ($0.913$).
  Zero-fit methods are shown at $0.01$\,s on the log axis.
  \label{fig:crown}]{%
    \includegraphics[width=0.46\textwidth,height=0.24\textheight,keepaspectratio]{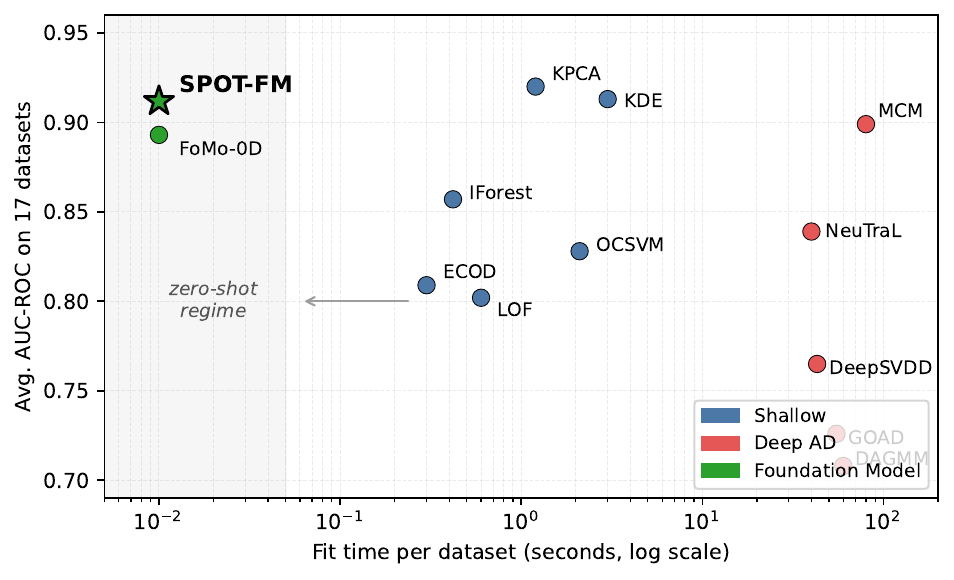}%
  }\hfill
  \subfigure[\textbf{Minimal-subset perturbation.}
  \emph{Top:} one normal row rendered as a synthetic negative at
  $\mu\!\to\!0$ (invisible), $\mu\!\approx\!0.4$ (hard), and
  $\mu\!\to\!1$ (trivial).
  \emph{Bottom:} the $\mu$-curriculum anneals
  $\text{Beta}(6,2)\!\to\!\text{Beta}(2,5)$ over the first 40\% of
  pre-training; fixing $\mu\!\sim\!\mathcal{U}(0.05,0.95)$ costs
  $-1.3$~ROC (Appendix~\ref{app:curriculum}).\label{fig:mechanism}]{%
    \includegraphics[width=0.50\textwidth,height=0.24\textheight,keepaspectratio]{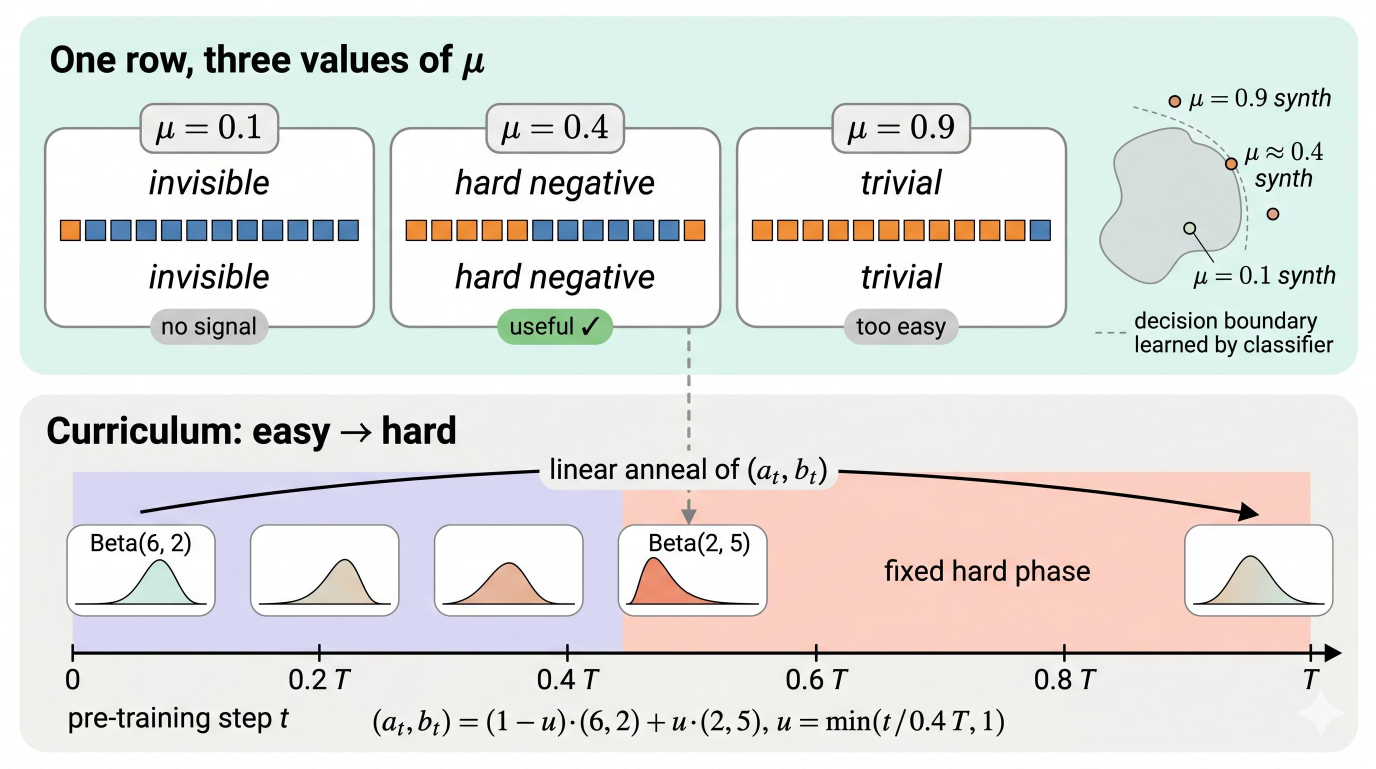}%
  }
  \caption{Headline result (left) and the mechanism that produces
  it (right).}
  \label{fig:teaser}
\end{figure*}

We present \textsc{SPOT-FM}, a foundation model whose synthetic
negatives come from a \emph{minimal-subset perturbation} sampler:
a fraction $\mu$ determines how many features are resampled per
synthetic anomaly. Varying $\mu$ during training exposes the
model to contrasts with different numbers of edited features. We lift
this sampler into the pre-training loop of a Tab2D
transformer~\citep{zhang2025mitra}. At inference the user supplies
only normal reference data. The frozen model instantiates a
test statistic from one portion of the reference set. The remaining
inliers calibrate the rejection rule. The test rejects when the
query's split-conformal p-value is at most the chosen level
(Eq.~\ref{eq:conformal-p}).
\paragraph{Contributions.}
\begin{enumerate}[leftmargin=*,itemsep=1pt]
  \item A zero-shot composite hypothesis test for tabular AD,
    requiring no per-dataset fitting or labeled anomalies, with
    finite-sample per-query false-positive control under null exchangeability.
  \item $0.912$ average AUC-ROC and $0.735$ AUC-PR on 17 tabular
    benchmarks, exceeding the reported \textsc{FoMo-0D} scores on
    $12{/}17$ datasets on each metric (Tables~\ref{tab:main-roc}
    and~\ref{tab:main-pr}).
  \item At test time, we average predictions over $216$ in-context
    configurations with no gradient updates (Appendix~\ref{app:inference}).
  \item A lower bound on quantile-box exits under the uniform
    sampler (Thm.~\ref{thm:power}), invariance to permutations of
    the constructed labeled support (Thm.~\ref{thm:exch}), and
    a deployment-risk identity with a signed label-risk gap
    (Prop.~\ref{thm:risk}).
\end{enumerate}

The rest of the paper is organized as follows.
\S\ref{sec:related} positions \textsc{SPOT-FM} among learned
tests and zero-shot AD methods. \S\ref{sec:method} describes the
method: the sampler (\S\ref{sec:method-sampler}), the
hypothesis-testing interpretation (\S\ref{sec:method-testing}),
and the Tab2D architecture. \S\ref{sec:theory} states three
structural properties with proof sketches. \S\ref{sec:exp}
reports empirical results on the 17 benchmarks.

\section{Background and Related Work}
\label{sec:related}

\paragraph{Zero-shot tabular anomaly detection.}
Classical and deep tabular AD
(\textsc{IForest}~\citep{liu2008isolation},
\textsc{OCSVM}~\citep{scholkopf2001estimating},
\textsc{DAGMM}~\citep{zong2018dagmm},
\textsc{GOAD}~\citep{bergman2020classification}) fit a fresh test
per dataset. Tabular foundation models inherit in-context learning
from PFNs~\citep{muller2022transformers,hollmann2023tabpfn}.
Mitra's Tab2D backbone~\citep{zhang2025mitra} uses this approach
for supervised tabular prediction.
\textsc{FoMo-0D}~\citep{shen2024fomo0d} adapts this recipe to AD
by pre-training on Gaussian-mixture tasks with covariance-inflated
outliers, inflating variances on a random subset of dimensions.
\textsc{SPOT-FM} uses a feature-subset sampler law on an observed
inlier row. Only $\lceil\mu F\rceil$ coordinates are resampled.
The rest are copied from that row, preserving their observed joint values.

\paragraph{Learned hypothesis tests.}
Our test framing connects to a body of work on learning a test
statistic from data. Classifier two-sample
tests~\citep{lopezpaz2017twosample,friedman2003twosample} train a
classifier to distinguish samples from two distributions and read
the accuracy as a test statistic. Deep-kernel two-sample
tests~\citep{liu2020deepkernel,kirchler2020featurized} learn a
kernel that maximizes test power. E-values and anytime-valid
inference~\citep{vovk2021evalues,ramdas2023game} offer a route to
testing under adaptivity and optional stopping. Conformal outlier
detection~\citep{bates2023conformal} turns an anomaly score into
per-row p-values using a held-out inlier sample. We apply split-conformal calibration to
the frozen \textsc{SPOT-FM} score for each new deployment
(Eq.~\ref{eq:conformal-p}). The guarantee applies to each fresh
query under null exchangeability.

\paragraph{Connection to classifier two-sample tests.}
\citet{lopezpaz2017twosample} showed that a classifier trained to
distinguish two samples provides a test statistic through its
held-out accuracy. \textsc{SPOT-FM} instantiates an analogous
idea for anomaly detection: the model is trained to classify
normal rows ($y=0$) vs.\ synthetic contrasts ($y=1$), and the
resulting score, averaged over in-context configurations, serves
as the test statistic $s_\theta(x)$.
The key difference is \emph{zero-shot generalization}: unlike a per-dataset classifier
test, the pre-trained model applies to any new reference set
without retraining.

\paragraph{Connection to kernel and deep-kernel tests.}
Deep-kernel MMD tests~\citep{liu2020deepkernel} learn a kernel
that maximizes test power against a specific alternative. Our
pre-training on synthetic tasks learns a representation for distinguishing
normal rows from the minimal-subset alternative family. The
$216$-configuration grid at inference averages scores over a structured
space of alternatives ($\mu$, strategy) and feature permutations.
The representation is frozen at deployment, and we calibrate the
resulting test statistic.

\paragraph{Pre-specified design and practical testing.}
At deployment, the model parameters are fixed and the
$216$-configuration grid is predetermined. We construct the labeled
supports before scoring the held-out calibration rows and the
test row $x$, and specify the rejection level in advance.
This fixed design does not cover repeated looks at accumulating
data, which always-valid inference is designed
for~\citep{johari2022always}.

Full per-family citations
are in Appendix~\ref{app:related}; Table~\ref{tab:salesman} summarizes the design comparison.

\begin{table}[t]
\centering
\caption{\textbf{Design comparison across representative tabular AD baselines.} Each row is a binary property of the training or inference pipeline. \textsc{SPOT-FM} combines zero-shot inference with per-feature tokenization, subset-based synthetic contrasts, and
tensorized multi-configuration inference.}
\label{tab:salesman}
\scriptsize
\setlength{\tabcolsep}{3pt}
\renewcommand{\arraystretch}{1.1}
\begin{tabular}{@{}p{0.48\columnwidth}cccc@{}}
\toprule
\textbf{Property} & \rotatebox{70}{\textsc{IForest}} & \rotatebox{70}{\textsc{DeepSVDD}} & \rotatebox{70}{\textsc{FoMo-0D}} & \rotatebox{70}{\textbf{\textsc{SPOT-FM}}} \\
\midrule
Zero-shot (no per-dataset fit)                    & $\times$     & $\times$     & $\checkmark$ & $\checkmark$ \\
No per-dataset HPO                                & $\times$     & $\times$     & $\checkmark$ & $\checkmark$ \\
No labeled anomalies at train time                & $\checkmark$ & $\checkmark$ & $\checkmark$ & $\checkmark$ \\
Per-feature tokens (per-column repr.)             & $\times$     & $\times$     & $\times$     & $\checkmark$ \\
Contrasts edited from observed rows (min-subset sampler) & $\times$     & $\times$     & $\times$     & $\checkmark$ \\
$\mu$-curriculum (hardness anneal)                & n/a          & n/a          & $\times$     & $\checkmark$ \\
Auxiliary $\mu$-prediction head                   & n/a          & n/a          & $\times$     & $\checkmark$ \\
Multi-configuration inference averaging           & $\times$     & $\times$     & $\times$     & $\checkmark$ \\
Single tensorized inference pass                  & $\times$     & $\checkmark$ & $\checkmark$ & $\times$ \\
Pre-trained on synthetic-task distribution        & $\times$     & $\times$     & $\checkmark$ & $\checkmark$ \\
\bottomrule
\end{tabular}
\end{table}

\section{SPOT-FM}
\label{sec:method}

\subsection{Overview}
\begin{figure*}[t]
  \centering
  \includegraphics[width=\textwidth,height=0.28\textheight,keepaspectratio]{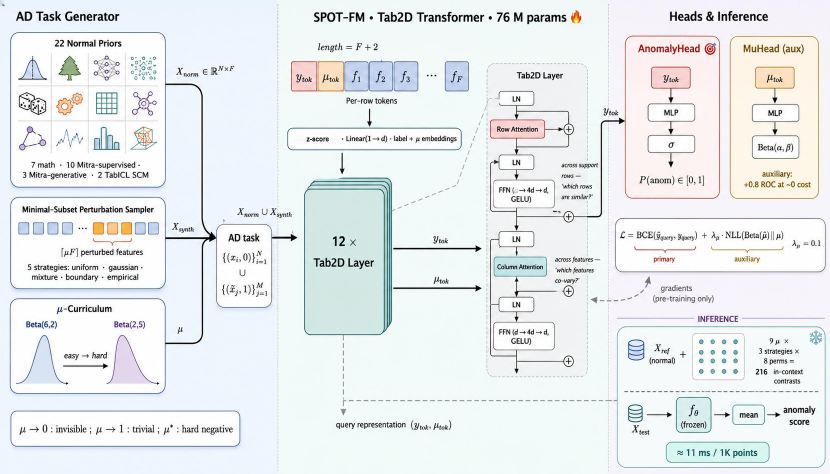}
  \caption{\textbf{SPOT-FM architecture.} The 12-layer development configuration is shown.
  A task generator couples
  22 normal priors with a $\mu$-curriculum-driven negative sampler;
  the Tab2D transformer ingests
  $[\,y_\text{tok} \,|\, \mu_\text{tok} \,|\, f_1 \dots f_F]$ and
  emits an anomaly score plus auxiliary $\mu$. Fire $=$ trainable
  during pre-training; snowflake $=$ frozen at inference. The displayed
  runtime is the workshop forward-pass timing (Table~\ref{tab:speed}).}
  \label{fig:arch}
\end{figure*}

\textsc{SPOT-FM} uses a Tab2D architecture pre-trained on a
distribution over AD tasks. Each task is a triple
$(X_\text{norm}, X_\text{synth}, X_\text{query})$: normal points
from a prior, matching synthetic negatives from our minimal-subset
perturbation sampler, and a query set. After pre-training,
the parameters $\theta$ are frozen.
By \emph{frozen} we mean the pre-trained parameters are held constant
at inference, with no fine-tuning or gradient updates.
Fig.~\ref{fig:arch} summarizes the flow;
notation is in Table~\ref{tab:notation}
(Appendix~\ref{app:notation}).

\subsection{AD Task Generator}
\label{sec:method-sampler}

The negative side is the design choice. Given a batch of normal
points $X \in \mathbb{R}^{N \times F}$, we perturb
$\lceil \mu F \rceil$ features per synthetic anomaly; the remaining
features are copied from the source row in $X$. We draw $\mu$ from a Beta distribution with
curriculum $\text{Beta}(6,2) \!\to\! \text{Beta}(2,5)$ (easy
$\to$ hard). The sampler then picks one of five perturbation
strategies
(\textsc{uniform}, \textsc{gaussian}, \textsc{mixture},
\textsc{boundary}, \textsc{empirical}); all but the last use an expansion
factor $\alpha$ that widens the observed feature range.

\paragraph{Perturbation strategies.}
For each perturbed coordinate $k\in\mathcal{I}$, let
$L_k = x_k^{\min} - \alpha|x_k^{\min}|$ and
$U_k = x_k^{\max} + \alpha|x_k^{\max}|$ be the expanded range.
The five strategies are:
\begin{equation}
\label{eq:negative-samplers}
\begin{aligned}
\textsc{uniform:} \quad
& \tilde{x}_k \sim \mathcal{U}[L_k, U_k] \\[4pt]
\textsc{gaussian:} \quad
& \tilde{x}_k \sim \mathrm{clip}\bigl(\mathcal{N}(\mu_k, (\beta\sigma_k)^2), L_k, U_k\bigr), \\
& \beta \sim \mathcal{U}(1,3) \\[4pt]
\textsc{mixture:} \quad
& \tilde{x}_k \sim \tfrac{1}{2}\,\mathcal{U}[L_k, U_k] \\
& \quad\quad{} + \tfrac{1}{2}\,\mathrm{clip}\bigl(\mathcal{N}(\mu_k, \sigma_k^2), L_k, U_k\bigr) \\[4pt]
\textsc{boundary:} \quad
& \tilde{x}_k \sim \mathcal{U}[L_k, q_k^{5}] \cup \mathcal{U}[q_k^{95}, U_k] \\[4pt]
\textsc{empirical:} \quad
& \tilde{x}_k = x_k^{(r)} + \varepsilon, \\
& r \sim \mathrm{Unif}\{1,\ldots,N\}, \\
& \varepsilon \sim \mathcal{N}(0, 0.01^2)
\end{aligned}
\end{equation}
At training time $s$ is sampled uniformly per task; at inference the
grid sweeps 3 strategies $\times$ 9 values of $\mu$ $\times$ 8
feature permutations $=$ 216 configurations
(Appendix~\ref{app:inference}).

\paragraph{$\mu$-curriculum.}
The Beta parameters anneal linearly over the first 40\% of training:
\[
(a_t, b_t) = (1{-}u)\,(6,2) + u\,(2,5),\quad u = \min(t\,/\,0.4T,\;1).
\]
Early training sees mostly large $\mu$, and late training sees mostly
small $\mu$ (Fig.~\ref{fig:mechanism}). In a development ablation,
drawing $\mu\sim\mathcal{U}(0.05,0.95)$ throughout training lowered
mean ROC-AUC by $0.013$ (Appendix~\ref{app:curriculum}).

\paragraph{Normal-data prior pool.}
The model must generalize to unseen tabular distributions at
inference. To achieve this, we pre-train on a diverse pool of 22
synthetic data generators (``priors'') organized into four families:

\emph{Hand-crafted families (7).} These cover canonical
distributional shapes: Gaussian (unimodal), Mixture (multi-modal
clusters), Manifold (low-dimensional structure embedded in high
dimensions), CorrelatedCluster (clusters with non-trivial
correlation structure), TreeBoundary (piecewise-linear decision
regions), Uniform (featureless baseline), and HeavyTail (Pareto-like
marginals). Together they ensure the model sees both
well-separated and overlapping cluster geometries.

\emph{Fitted-model priors (10).} Four model types also appear in
Mitra's fitted-tree priors~\citep{zhang2025mitra}: decision tree,
random forest, extra trees and gradient boosting. Our pool also
includes kNN, logistic regression, a neural network, LightGBM,
XGBoost and CatBoost.

\emph{Generative priors (3) and TabICL SCMs (2).} We add three
generative priors (SampleRF, SampleGP, TabPFN-style) and two
structural-causal-model priors (MLP-SCM, Tree-SCM), the latter
producing features with causal DAG structure.

The four families are mixed with weights 20\%/35\%/25\%/20\%.
Each training batch draws one prior, samples fresh $(N, F)$ with
$N\in[50,1000]$ and $F\in[5,500]$, and produces a complete AD
task (Algorithm~\ref{alg:task}). A detailed per-prior description
is in Appendix~\ref{app:priors}.

\begin{algorithm}[t]
\caption{AD task (one batch)}\label{alg:task}
\begin{algorithmic}[1]
  \STATE Draw prior $\pi$, features $F$, samples $N$, strategy $s$, $\alpha$
  \STATE $X_\text{norm}\leftarrow \pi.\text{sample}(N, F)$
  \STATE $\mu \sim \text{Beta}(a_t, b_t)$  \COMMENT{curriculum}
  \STATE Choose $\lceil \mu F\rceil$ feature indices $\mathcal{I}$ per row
  \STATE $X_\text{synth}\leftarrow X_\text{norm}$; $X_\text{synth}[:,\mathcal{I}]\leftarrow \text{Sampler}_s(\alpha)$
  \STATE Split into support $(X_\text{norm}\cup X_\text{synth})$ and query
\end{algorithmic}
\end{algorithm}

\paragraph{Why minimal-subset perturbation.}
We choose minimal-subset perturbation because each synthetic
anomaly starts from an inlier row. Copying the unperturbed
coordinates preserves their joint values. Resampling the selected
coordinates can disrupt their dependence on the copied features.
\textsc{FoMo-0D} also perturbs a random
subset of dimensions, but it draws each outlier from a
variance-inflated Gaussian mixture instead of editing an observed
row. The parameter $\mu$ controls the number of coordinates resampled.
How easily a contrast can be distinguished also depends on the
inlier distribution and the resampling strategy.

\paragraph{Why frame AD as a hypothesis test.}
Many tabular AD methods output a numeric score but leave the
decision threshold to the user. Framing the problem as a composite
hypothesis test makes the structure explicit. Under $H_0$ the row
comes from the reference distribution, the test statistic is the
model's anomaly score, and the alternative is defined by the sampler
law. A held-out inlier sample sets the rejection threshold.

\subsection{Hypothesis-testing interpretation}
\label{sec:method-testing}
At deployment, given user reference $X_{\mathrm{ref}}$ and test
row $x$, split the reference independently of its values into
$X_{\mathrm{fit}}$ and $m$ held-out inliers
$X_{\mathrm{cal}}=(x_1,\ldots,x_m)$. We frame the decision as
\[
H_0:\; x\sim P_0,\qquad H_1:\; x\sim Q_{s,\alpha,\mu}(\cdot\mid X_{\mathrm{fit}}),
\]
where $P_0$ is the reference inlier distribution. Under $H_0$, $x$
is a fresh inlier. The alternative family consists of sampler laws
$Q_{s,\alpha,\mu}(\cdot\mid X_{\mathrm{fit}})\ne P_0$ obtained by
perturbing a fresh draw from $P_0$ using statistics of $X_{\mathrm{fit}}$
(\S\ref{sec:method-sampler}). The synthetic contrasts in the labeled
support edit rows of $X_{\mathrm{fit}}$ itself.

\paragraph{Rejection rule.}
Use $X_{\mathrm{fit}}$ alone to set preprocessing and generate the
labeled supports for the 216 inference configurations
(\S\ref{sec:method-inference}).
Hold these supports, feature permutations and sampler draws fixed.
Score every calibration row and each fresh query with the same
row-wise map $s_\theta(\cdot)$, averaging predicted anomaly probabilities
over the configurations. Each row is scored against the fixed supports independently
of the other query rows. At nominal level $\alpha_{\mathrm{test}}$, use
the split-conformal rule~\citep{bates2023conformal}
\begin{equation}
 p(x)=\frac{1+\sum_{i=1}^{m}\mathbf{1}\{s_\theta(x_i)\ge s_\theta(x)\}}{m+1}.
 \label{eq:conformal-p}
\end{equation}
Reject $H_0$ when $p(x)\le\alpha_{\mathrm{test}}$.
Conditional on the fixed scoring context, suppose the calibration rows
and the fresh null query are exchangeable. Their scores are then
exchangeable: the query's descending rank with random tie-breaking is
uniform on $\{1,\ldots,m+1\}$, and counting ties with $\ge$ can only
increase its rank. Hence the probability of rejecting $H_0$, over the
calibration rows and fresh query given the scoring context, is at most
$\lfloor(m+1)\alpha_{\mathrm{test}}\rfloor/(m+1)\le\alpha_{\mathrm{test}}$.
At $5\%$, rejection is possible for $m\ge19$. Calibration requires
only inliers and leaves the pre-trained parameters frozen.

\paragraph{Sampler exit and test power.}
Let $\widehat S=\prod_j[\hat q_j^{0.05},\hat q_j^{0.95}]$ be the
coordinatewise quantile box of $X_{\mathrm{fit}}$, and let
$L_S(x)=\mathbf{1}\{x\notin\widehat S\}$. Theorem~\ref{thm:power}
bounds the probability that a uniform-sampler contrast exits this box
when its source lies inside. Power of the calibrated test against $Q$
is $\Pr_Q\{p(x)\le\alpha_{\mathrm{test}}\}$. It depends on how the frozen
score ranks alternative queries among the calibration inliers.

\subsection{Tab2D Transformer}
Each training row is packed as a length-$(F+2)$ token sequence
$[\,y_\text{tok} \,|\, \mu_\text{tok} \,|\, f_1 \dots f_F]$ where
$y_\text{tok}$ carries the binary label (0, 1, or \textsc{[mask]})
and $\mu_\text{tok}$ embeds the task's $\mu$ value. Conditioning
the representation on $\mu$ lets the frozen model adapt across
deployment configurations where $\mu$ varies
(Appendix~\ref{app:inference}). The backbone is
a stack of Tab2D layers~\citep{zhang2025mitra} alternating (i) \emph{row
attention} that lets query rows attend to support rows and (ii)
\emph{column attention} that lets each row attend across its
features. Each Tab2D layer applies four sub-blocks with residual
connections:
\begin{align}
\text{LN} &\to \text{RowAttn} \to \text{LN} \to \text{FFN} \nonumber\\
           &\to \text{LN} \to \text{ColAttn} \to \text{LN} \to \text{FFN}.
\end{align}
Row attention lets each query row attend to every support row
(cross-attention over samples, enabling ``which reference rows is
this query similar to?''). Column attention lets each row attend
across its own features (self-attention over columns, enabling
``which feature combinations are unusual?''). This dual-axis
design enables the model to jointly reason about inter-sample
similarity and intra-sample feature interactions. Appendix~\ref{app:arch}
gives the parameter breakdown for the 12-layer development configuration.
An \textsc{AnomalyHead} emits a
per-row anomaly logit; a \textsc{MuHead} reconstructs the
task-level $\mu$ signal from the shared representation (output as
a Beta), acting as an auxiliary regularizer during pre-training
(Appendix~\ref{app:ablation}). The training loss combines
binary cross-entropy on the anomaly label with a small auxiliary
$\mu$-prediction term,
\begin{equation}
  \mathcal{L} =
    \underbrace{\operatorname{BCE}(\hat y_\text{query}, y_\text{query})}_{\text{primary}}
    \;+\; \lambda_\mu\,\underbrace{\operatorname{NLL}(\text{Beta}(\hat \mu)\,\Vert\, \mu)}_{\text{auxiliary}},
  \label{eq:loss}
\end{equation}
with $\lambda_\mu=0.1$. In a development ablation the auxiliary
term adds $0.008$ to mean ROC-AUC ($0.805\to 0.813$,
Appendix~\ref{app:ablation}) at negligible compute cost, and
is retained in the final model. Muon
~\citep{jordan2024muon} optimizes the 2-D attention weights; AdamW
handles the rest; precision is bfloat16 with gradient scaling.
Appendix~\ref{app:arch} lists parameter counts and optimizer
hyperparameters.

\subsection{Inference: In-Context Synthetic Contrasts}
\label{sec:method-inference}
Given support inliers $X_\text{fit}$ and test points $X_\text{test}$,
we freeze the pre-trained parameters and build each
support entirely from $X_\text{fit}$ and
the task generator's synthetic negatives, no real labeled
anomalies, no gradient updates, no per-dataset HPO.  Following
standard PFN inference practice~\citep{hollmann2023tabpfn},
scores are averaged over a small grid of
in-context task configurations: $9$ perturbation fractions
$\mu \in \{0.1, 0.2, \dots, 0.9\}$, $3$ sampling strategies
(\textsc{uniform}, \textsc{mixture}, \textsc{boundary}), and $8$
random feature permutations. Averaging the configuration-level anomaly
probabilities gives the test statistic $s_\theta(x)$.
For each support we generate $X_\text{synth}$ once from
$X_\text{fit}$ and use the resulting labeled rows
$X_\text{fit}$ (label 0) $\cup\, X_\text{synth}$ (label 1) for all
calibration and test queries.

\section{Structural Properties of the Learned Test}
\label{sec:theory}

We state three structural properties of the deployed test. Full
proofs are in Appendix~\ref{app:structure}; here we give the
statements and proof intuitions.

\subsection{Box-exit bound for the sampler}

\begin{theorem}[Sampler box exit]\label{thm:power-main}
Fix $X_{\mathrm{fit}}$, the expansion factor $\alpha$, and a source
row $x\in\widehat S$. Under the \textsc{uniform} sampler with
$k=\lceil\mu F\rceil$, let $\delta_{\min}$ be the minimum exit
probability over all selectable coordinates, assigning zero to a
zero-width sampling interval. Then
\[
\Pr\bigl(\tilde x\notin\widehat S\mid x,X_{\mathrm{fit}},\alpha,k\bigr)
\;\ge\;1-(1-\delta_{\min})^k.
\]
\end{theorem}
\emph{Proof sketch.} Conditional on the selected subset, each
perturbed coordinate independently exits the quantile interval
with probability at least $\delta_{\min}$. The contrast fails to
exit only if all $k$ coordinates stay inside, which happens with
probability at most $(1-\delta_{\min})^k$. Averaging over the
selected subset gives the claim. \hfill$\square$

The \textsc{boundary} sampler exits the quantile box with probability
one if its selected tail interval has positive length. A zero-length
tail at a quantile endpoint is handled separately in Appendix~\ref{sec:boundary}.

\subsection{Permutation invariance for a fixed labeled support}

\begin{theorem}[Fixed-support invariance]\label{thm:exch-main}
For a frozen Tab2D predictor $f_\vartheta$ and a constructed labeled support
$(X_S,y_S)$, suppose the predictor
uses token-wise normalization, no row-position signal and symmetric
padding masks. For any joint permutation $\sigma$ of its real rows
and labels and any query $x$,
\[
 f_\vartheta(\sigma X_S,\sigma y_S,x)=f_\vartheta(X_S,y_S,x).
\]
\end{theorem}
\emph{Proof sketch.} Column attention acts within each row and
commutes with any row permutation. Row attention is equivariant
because no row-position encoding exists and the attention mask is
permuted with the rows. The composition of equivariant layers
preserves equivariance through the full stack. For a fixed query,
reordering the support keys and values together leaves the final
readout invariant (Architectural condition~\ref{cond:arch_row_exch}). \hfill$\square$

Averaging the scores inherits this invariance
when each labeled support is reordered after construction. The exchangeability used in
Eq.~\eqref{eq:conformal-p} is an assumption on the calibration rows
and null query.

\subsection{Deployment-risk decomposition}

\begin{proposition}[Risk decomposition]\label{thm:risk-main}
Let $R_{\mathcal T}$ be the pre-training risk under clipped BCE and
$\mathcal P^{\mathrm{exit}}$ the deployment distribution with query
labels replaced by $L_S$. For each fixed $\theta$, define the signed
label residual
\[
 \Delta_\theta=R_{\mathcal P}(\theta)-R_{\mathcal P^{\mathrm{exit}}}(\theta).
\]
Then
\[
 R_{\mathcal P}(\theta)=R_{\mathcal T}(\theta)
 +\bigl[R_{\mathcal P^{\mathrm{exit}}}(\theta)-R_{\mathcal T}(\theta)\bigr]
 +\Delta_\theta.
\]
\end{proposition}

\paragraph{Interpretation.}
\begin{enumerate}[leftmargin=*,itemsep=0pt]
  \item \emph{Pre-training fit.} $R_{\mathcal T}$ measures the
    expected loss on synthetic training tasks.
  \item \emph{Task shift.} The middle term compares that risk with
    the risk on exit-labeled deployment tasks. It includes
    changes in the task distribution, labels and scoring protocol.
  \item \emph{Label mismatch.} The signed residual $\Delta_\theta$
    measures the change in loss when the same deployment predictions
    are evaluated against real labels in place of box-exit labels.
\end{enumerate}

\section{Experiments}
\label{sec:exp}
\begin{table*}[!tbp]
\centering
\caption{\textbf{Ranking performance on 17 tabular benchmarks (AUC-ROC).} \textsc{SPOT-FM} attains the highest mean among the displayed methods. Best per row in {\color{red}\textbf{red}}, second-best in {\color{blue}blue}. Ties at the displayed precision share a color. \textsc{SPOT-FM} and \textsc{FoMo-0D}~\citep{shen2024fomo0d} are zero-shot methods. The other baselines are fit per dataset.}
\label{tab:main-roc}
\scriptsize
\setlength{\tabcolsep}{1.55pt}
\begin{tabular}{lcccccccccccccc}
\toprule
Dataset & \textsc{IForest} & \textsc{LOF} & \textsc{OCSVM} & \textsc{ECOD} & \textsc{EIF} & \textsc{GOAD} & \textsc{DAGMM} & \textsc{DeepSVDD} & \textsc{NeuTraL} & \textsc{ICL} & \textsc{NPT-AD} & \textsc{MCM} & \textsc{FoMo-0D} & \textsc{SPOT-FM} \\
\midrule
arrhythmia  & 0.811 & 0.783 & 0.788 & 0.688 & \second{0.825} & 0.690 & 0.704 & 0.797 & 0.790 & \best{0.827} & 0.714 & 0.804 & 0.790 & 0.806 \\
breastw  & 0.983 & 0.843 & 0.986 & 0.978 & \best{0.993} & 0.884 & 0.795 & 0.940 & 0.918 & 0.976 & 0.984 & \second{0.992} & \second{0.992} & 0.982 \\
campaign  & 0.731 & 0.688 & 0.759 & 0.762 & 0.761 & 0.523 & 0.592 & 0.504 & 0.677 & 0.741 & \second{0.785} & \best{0.853} & 0.653 & 0.777 \\
cardio  & 0.929 & 0.870 & 0.952 & 0.791 & 0.935 & 0.761 & 0.744 & 0.820 & 0.822 & 0.904 & 0.933 & \second{0.953} & 0.943 & \best{0.962} \\
cardiotocography  & 0.727 & 0.643 & 0.751 & \second{0.791} & 0.737 & 0.546 & 0.619 & 0.496 & 0.718 & 0.621 & 0.719 & 0.728 & 0.722 & \best{0.796} \\
glass  & 0.693 & 0.718 & 0.576 & 0.672 & 0.848 & 0.590 & 0.618 & 0.688 & 0.747 & \second{0.874} & 0.786 & 0.772 & \best{0.983} & 0.873 \\
ionosphere  & 0.913 & 0.923 & 0.890 & 0.848 & 0.949 & 0.923 & 0.726 & 0.913 & 0.956 & 0.975 & \best{0.977} & 0.964 & 0.966 & \second{0.976} \\
mammography  & 0.850 & 0.844 & 0.889 & 0.865 & 0.879 & 0.668 & 0.746 & 0.753 & 0.660 & 0.680 & \second{0.890} & 0.869 & 0.691 & \best{0.901} \\
optdigits  & 0.805 & 0.837 & 0.604 & 0.584 & 0.791 & 0.682 & 0.470 & 0.680 & 0.862 & 0.890 & 0.870 & \best{0.973} & 0.853 & \second{0.968} \\
pendigits  & 0.964 & 0.870 & 0.953 & 0.928 & 0.971 & 0.486 & 0.472 & 0.495 & 0.977 & 0.921 & \best{0.999} & 0.989 & 0.981 & \second{0.996} \\
pima  & 0.696 & 0.674 & 0.685 & 0.598 & \second{0.767} & 0.577 & 0.593 & 0.645 & 0.655 & 0.693 & 0.736 & 0.720 & \best{0.805} & 0.689 \\
satellite  & 0.773 & 0.707 & 0.683 & 0.696 & 0.773 & 0.739 & 0.733 & 0.736 & 0.824 & \second{0.858} & 0.799 & 0.774 & 0.850 & \best{0.888} \\
satimage-2  & 0.992 & 0.822 & 0.989 & 0.966 & 0.995 & 0.992 & 0.913 & 0.917 & 0.963 & 0.987 & \best{1.000} & 0.990 & 0.984 & \second{0.997} \\
shuttle  & 0.996 & 0.881 & 0.995 & 0.996 & 0.997 & 0.963 & 0.899 & 0.997 & \second{0.998} & 0.995 & 0.996 & \second{0.998} & \second{0.998} & \best{0.999} \\
thyroid  & 0.963 & 0.936 & \second{0.980} & 0.931 & \best{0.989} & 0.866 & 0.791 & 0.934 & 0.954 & 0.949 & 0.977 & 0.977 & 0.968 & 0.973 \\
wbc  & 0.958 & 0.916 & 0.968 & 0.913 & \best{0.998} & 0.708 & 0.811 & 0.936 & 0.832 & 0.926 & 0.960 & 0.976 & \second{0.996} & 0.946 \\
wine  & 0.781 & 0.684 & 0.622 & 0.745 & 0.970 & 0.752 & 0.816 & 0.759 & 0.912 & 0.913 & 0.959 & 0.950 & \best{0.999} & \second{0.972} \\
\midrule
\textbf{Average}  & 0.857 & 0.802 & 0.828 & 0.809 & 0.893 & 0.726 & 0.708 & 0.765 & 0.839 & 0.866 & 0.887 & \second{0.899} & 0.893 & \best{0.912} \\
\bottomrule
\end{tabular}
\end{table*}

\begin{table}[!htbp]
\centering
\caption{Workshop-reported timings on a single V100. The \textsc{SPOT-FM} value is for one forward pass on 1,000 rows. End-to-end latency for the ranking evaluation was not recorded.}
\label{tab:speed}
\small
\setlength{\tabcolsep}{4pt}
\begin{tabular}{lrr}
\toprule
Method & Fit time & Inference (/ 1K) \\
\midrule
IForest             & 0.42\,s & 18\,ms \\
OCSVM               & 2.1\,s  & 35\,ms \\
DeepSVDD            & 43\,s   & 24\,ms \\
DAGMM               & 60\,s   & 30\,ms \\
\midrule
\textbf{SPOT-FM (ours)} & \textbf{0\,s} & \textbf{11\,ms} \\
\bottomrule
\end{tabular}
\end{table}

\subsection{Setup}
\label{sec:exp-setup}
We evaluate on 17 tabular AD benchmarks, comprising 15 from ODDS
plus \textsc{campaign} and \textsc{cardiotocography} from
ADBench~\citep{han2022adbench}. For the \textsc{SPOT-FM} ranking
results we use 50\% of inliers for the support and the remaining
50\% of inliers plus all outliers for the test set.
We compare against 13 baselines spanning shallow, deep, and foundation-model
families, including
\textsc{FoMo-0D}~\citep{shen2024fomo0d},
\textsc{MCM}~\citep{yin2024mcm},
\textsc{GOAD}~\citep{bergman2020classification},
\textsc{DAGMM}~\citep{zong2018dagmm}, and
\textsc{NeuTraL}~\citep{qiu2021neutral}. Baseline scores come from
prior evaluations~\citep{yin2024mcm,ye2025drl,hirth2024ncsbad}
with differences in splits and dataset versions. Some entries average
reported values. The \textsc{FoMo-0D} score on \textsc{arrhythmia}
is from our own run (details in Appendix~\ref{app:stats}).

For \textsc{SPOT-FM} we use per-feature $z$-score normalization
and the $216$-configuration inference protocol. The archived run
record is identified in Appendix~\ref{app:arch}.

\subsection{Ranking performance on 17 tabular benchmarks}
\label{sec:exp-effective}

\textsc{SPOT-FM} obtains $0.912$ average AUC-ROC
(Table~\ref{tab:main-roc}) and $0.735$ AUC-PR
(Table~\ref{tab:main-pr}), ranking first and third, respectively,
among the displayed methods. \textsc{MCM} ($0.751$) and \textsc{FoMo-0D}
($0.748$) have higher mean AUC-PR. AUC-ROC integrates the true-positive
rate across the false-positive-rate axis under the original support split.
At a nominal $5\%$ level
with $19$ calibration inliers, an equal-variance binormal score model
gives an estimated mean power of $0.622$ from the ROC-AUCs. The saved
AUCs alone cannot determine the observed rejection rate
(Appendix~\ref{app:stats}).

\paragraph{Per-dataset observations.}
The tabulated \textsc{SPOT-FM} score exceeds the \textsc{FoMo-0D}
score on $12{/}17$ datasets on each metric, with the
largest ROC gains on \textsc{mammography} ($+0.21$),
\textsc{campaign} ($+0.12$), and \textsc{optdigits} ($+0.11$),
and the largest PR gains on \textsc{pendigits} ($+0.24$),
\textsc{mammography} ($+0.13$), and \textsc{optdigits} ($+0.13$).
Per-dataset comparisons appear in Appendix~\ref{app:stats}.

\subsection{Structural properties of the test}
\label{sec:exp-structural}

\paragraph{Sampler exits and support permutations.}
Appendix~\ref{app:ht-restatement} restates three structural
properties in hypothesis-testing language. The first is a
data-dependent exit bound. Under the uniform-sampler alternative
with perturbation cardinality $k=\lceil\mu F\rceil$, the probability
of a box exit is at least $1-(1-\delta_{\min})^k$ conditional on the
source row lying in the empirical quantile box (Thm.~\ref{thm:power}).
The second property is permutation invariance. The test statistic
is invariant to the order of the constructed support when rows and
labels are permuted together (Thm.~\ref{thm:exch}).

\paragraph{Deployment-risk decomposition and inference cost.}
Proposition~\ref{thm:risk} writes the deployment risk as the
pre-training risk plus a task-shift term and a signed label residual
$\Delta_\theta$. The AUCs reported here do not estimate those terms.
\textsc{SPOT-FM} requires no per-dataset parameter fitting.
The workshop reported approximately 11\,ms per 1K rows on a single
V100 for its forward pass (Table~\ref{tab:speed}).

\section{Conclusions}
\label{sec:concl}

We showed that tabular anomaly detection can be realized as a
zero-shot composite hypothesis test. Pre-training on synthetic tasks
generated by minimal-subset perturbation lets \textsc{SPOT-FM}
instantiate a test statistic from a user-supplied reference set
with frozen parameters. A split-conformal rejection rule gives finite-sample
per-query false-positive control when the held-out inliers and null
query are exchangeable given the fixed support. The uniform sampler
admits a data-dependent bound on quantile-box exits, and \textsc{SPOT-FM}
obtains $0.912$ mean AUC-ROC and $0.735$ mean AUC-PR.

The main limitation is alternative-hypothesis coverage. How much
power the calibrated score retains against real anomalies depends
on their score distribution relative to inliers. The natural
next step is to broaden the alternative family by mixing real
tabular corpora into pre-training. Several open questions connect
\textsc{SPOT-FM} to the broader testing literature: (i) can the
frozen test be made anytime-valid via e-value calibration,
enabling optional stopping? (ii) can the alternative family be
broadened to approach consistency against richer alternative
classes?

\bibliographystyle{icml2025}
\bibliography{refs}

\newpage
\onecolumn
\appendix
\section*{Appendix Overview}
\label{app:overview}

This appendix is organized to mirror the paper's flow.

\begin{itemize}[leftmargin=2em,itemsep=2pt]
  \item \textbf{\ref{app:notation}.} Notation \dotfill p.~\pageref{app:notation}
  \item \textbf{\ref{app:sampler}.} Sampler: strategies and curriculum \dotfill p.~\pageref{app:sampler}
    \begin{itemize}[leftmargin=1.5em,itemsep=0pt]
      \item[\textbf{\ref{app:sampler-math}}] Perturbation strategies \dotfill p.~\pageref{app:sampler-math}
      \item[\textbf{\ref{app:curriculum}}] $\mu$-curriculum schedule \dotfill p.~\pageref{app:curriculum}
    \end{itemize}
  \item \textbf{\ref{app:related}.} Related work, extended \dotfill p.~\pageref{app:related}
  \item \textbf{\ref{app:arch}.} Architecture, training, and ablations \dotfill p.~\pageref{app:arch}
    \begin{itemize}[leftmargin=1.5em,itemsep=0pt]
      \item[\textbf{\ref{app:priors}}] Prior pool: detailed taxonomy \dotfill p.~\pageref{app:priors}
      \item[\textbf{\ref{app:inference}}] Inference-time configuration averaging \dotfill p.~\pageref{app:inference}
      \item[\textbf{\ref{app:ablation}}] Ablation: auxiliary $\mu$ head \dotfill p.~\pageref{app:ablation}
    \end{itemize}
  \item \textbf{\ref{app:stats}.} Statistical comparison and per-dataset discussion \dotfill p.~\pageref{app:stats}
  \item \textbf{\ref{app:ht-restatement}.} Structural properties restated in hypothesis-testing language \dotfill p.~\pageref{app:ht-restatement}
  \item \textbf{\ref{app:structure}.} Structural properties of the sampler and predictor \dotfill p.~\pageref{app:structure}
    \begin{itemize}[leftmargin=1.5em,itemsep=0pt]
      \item[\textbf{\ref{sec:setting}}] Setting, notation, and assumptions \dotfill p.~\pageref{sec:setting}
      \item[\textbf{\ref{sec:boundary}}] Exit behavior of minimal-subset perturbation \dotfill p.~\pageref{sec:boundary}
      \item[\textbf{\ref{sec:zero_shot}}] Labeled-support permutation invariance and deployment-risk accounting \dotfill p.~\pageref{sec:zero_shot}
      \item[\textbf{\ref{sec:supporting}}] Supporting results: inference, curriculum, auxiliary supervision \dotfill p.~\pageref{sec:supporting}
      \item[\textbf{\ref{sec:limits}}] Limits of the analysis \dotfill p.~\pageref{sec:limits}
    \end{itemize}
\end{itemize}

\section{Notation}
\label{app:notation}

Table~\ref{tab:notation} collects the notation used throughout the paper. Symbols are grouped by theme; the table is cross-referenced from the Method (\S\ref{sec:method}) and from the Setting in the theory appendix (\S\ref{sec:setting}).

\begin{table}[!htbp]
\centering
\small
\caption{\textbf{Notation (part 1 of 2).} Data, tasks, sampler, and operational region.}
\label{tab:notation}
\begin{tabular}{@{}p{0.32\linewidth}p{0.60\linewidth}@{}}
\toprule
\textbf{Symbol} & \textbf{Meaning} \\
\midrule
\multicolumn{2}{@{}l}{\emph{Data / feature space}} \\
\midrule
$\mathcal X=\mathbb R^F$ & Feature space ($F$-dimensional Euclidean) \\
$F$ & Number of features \\
$N$ & Number of rows in a batch \\
$x$ & A single row (feature vector) \\
$\tilde x$ & A synthetic negative produced by the sampler \\
$X$ & Batch matrix of rows, $X\in\mathbb R^{N\times F}$ \\
$\pi$ & A normal-data prior on $\mathcal X$ \\
$\Pi=\{\pi_1,\ldots,\pi_{22}\}$ & Pool of 22 normal-data priors \\
$w_i$ & Mixture weight of prior $\pi_i$ \\
$\mathcal Z$ & Set of 5 perturbation strategies: uniform, gaussian, mixture, boundary, empirical \\
$\mu_k,\sigma_k$ & Per-feature empirical mean and standard deviation \\
$x_k^{\min},x_k^{\max}$ & Per-feature empirical min and max \\
$q_k^{5},q_k^{95}$ & Empirical 5th and 95th percentiles of feature $k$ \\
\midrule
\multicolumn{2}{@{}l}{\emph{Task / support / query}} \\
\midrule
$\tau=(X_S,y_S,X_Q,y_Q)$ & In-context task: labeled support plus labeled query \\
$X_S,y_S$ & Labeled in-context support (features and binary labels) \\
$X_Q,y_Q$ & Labeled query set \\
$X_{\mathrm{norm}},X_{\mathrm{synth}}$ & Pre-training task components: normal rows and sampler-generated contrasts \\
$X_{\mathrm{ref}}$ & User-supplied inlier reference at deployment \\
$X_{\mathrm{fit}}, X_{\mathrm{cal}}$ & Disjoint support-construction and calibration subsets of $X_{\mathrm{ref}}$ for the calibrated test \\
$X_{\mathrm{test}}$ & Deployment test set \\
$y_{\mathrm{tok}},\mu_{\mathrm{tok}}$ & Label and $\mu$ input tokens fed to the predictor \\
\midrule
\multicolumn{2}{@{}l}{\emph{Sampler parameters}} \\
\midrule
$\mu\in(0,1)$ & Perturbation fraction (fraction of features perturbed per synthetic row) \\
$k=\lceil\mu F\rceil$ & Perturbation cardinality (number of perturbed features) \\
$\alpha\in[0.05,0.5]$ & Range-expansion factor \\
$s\in\mathcal Z$ & Sampler strategy \\
$\mathcal I\subseteq\{1,\ldots,F\}$ & Random perturbation index set, $|\mathcal I|=k$ \\
$L_k,U_k$ & Expanded feature range: $L_k=x_k^{\min}-\alpha|x_k^{\min}|$, $U_k=x_k^{\max}+\alpha|x_k^{\max}|$ \\
$\mathsf{Sampler}_{s,\alpha,\mu}(x)$ & Sampler law mapping row $x$ to a synthetic negative \\
$\mathrm{Beta}(a_t,b_t)$ & Curriculum Beta schedule over $\mu$ at step $t$ \\
\midrule
\multicolumn{2}{@{}l}{\emph{Empirical operational region and labeling oracle}} \\
\midrule
$\widehat S(X_{\mathrm{fit}})$ & Empirical quantile box: $\prod_j[\hat q_j^{0.05},\hat q_j^{0.95}]$ \\
$\mathcal P_j(\widehat S)$ & Per-coordinate projection $[\hat q_j^{0.05},\hat q_j^{0.95}]$ \\
$L_S(x;X_{\mathrm{fit}})$ & Exit-rule labeling oracle: $\mathbf 1\{x\notin\widehat S(X_{\mathrm{fit}})\}$ \\
$\delta_k(\alpha;X_{\mathrm{fit}})$ & Per-feature exit probability under uniform \\
$\delta_{\min}$ & Worst-case per-feature exit probability \\
\bottomrule
\end{tabular}
\end{table}

\begin{table}[!htbp]
\centering
\small
\caption{\textbf{Notation (part 2 of 2).} Predictor, loss, distributions, assumptions (continues Table~\ref{tab:notation}).}
\label{tab:notation-b}
\begin{tabular}{@{}p{0.32\linewidth}p{0.60\linewidth}@{}}
\toprule
\textbf{Symbol} & \textbf{Meaning} \\
\midrule
\multicolumn{2}{@{}l}{\emph{Predictor and inference}} \\
\midrule
$\theta$ & Predictor parameters fixed at deployment \\
$\mathcal F$ & Predictor class \\
$f_\vartheta(X_S,y_S,X_Q)$ & Per-configuration in-context prediction from a frozen Tab2D map \\
$\bar f_\theta(X_{\mathrm{fit}},X_Q)$ & Deployed score averaged over the inference grid \\
$c\in\mathcal C$ & Inference configuration: perturbation fraction, strategy and permutation index \\
$\mathcal C$ & Deployed configuration grid ($|\mathcal C|=216$) \\
$K_{c,\omega}(X_{\mathrm{fit}})$ & Labeled support under configuration $c$ and fixed random draw $\omega$ \\
$\pi_{\mathrm{perm}}$ & Feature permutation applied to support and query \\
\midrule
\multicolumn{2}{@{}l}{\emph{Loss and risk}} \\
\midrule
$\ell(\hat y,y)$ & Per-row binary cross-entropy (implementation) \\
$\ell_\epsilon(p,y)$ & Clip-before-BCE loss on the $\epsilon$-clipped probability \\
$\epsilon\in(0,1/2)$ & BCE clipping parameter ($\sim 10^{-6}$) \\
$B=\log(1/\epsilon)$ & Clipped-BCE upper bound \\
$R_{\mathcal D}(\theta)$ & Expected loss of $\theta$ under distribution $\mathcal D$ \\
$\widehat R_{\mathcal T}(\theta)$ & Empirical loss over $T$ pre-training tasks \\
$\mathcal L$ & Total training loss: primary BCE $+$ $\lambda_\mu\cdot$ auxiliary NLL \\
$\lambda_\mu$ & Auxiliary-loss weight ($\lambda_\mu=0.1$) \\
\midrule
\multicolumn{2}{@{}l}{\emph{Distributions and shift}} \\
\midrule
$\mathcal T$ & Pre-training task distribution \\
$\mathcal P$ & Deployment task distribution (real features, real labels) \\
$\mathcal P^{\mathrm{exit}}$ & Deployment distribution relabeled by exit oracle $L_S$ \\
\midrule
\multicolumn{2}{@{}l}{\emph{Assumptions and residuals}} \\
\midrule
(A2),(A3),(A5) & Coordinate indep.\ (uniform), per-feature exit probability, clipped-BCE boundedness \\
Arch.\ cond.\ \ref{cond:arch_row_exch} & Row-permutation equivariance of the predictor \\
$\Delta_\theta$ & Signed deployment label gap $R_{\mathcal P}(\theta)-R_{\mathcal P^{\mathrm{exit}}}(\theta)$ \\
$\sigma\in S_N$ & Joint row permutation on the support \\
\bottomrule
\end{tabular}
\end{table}

\section{Sampler: strategies and curriculum}
\label{app:sampler}

\subsection{Perturbation strategies}
\label{app:sampler-math}

Given a batch of normal points $X \in \mathbb{R}^{N \times F}$, the
minimal-subset sampler generates a synthetic negative
$\tilde x \in \mathbb{R}^F$ for each row $x \in X$ as follows.  We
first sample the perturbation fraction $\mu \sim \text{Beta}(a_t,
b_t)$ (see \S\ref{app:curriculum}) and select an index set
$\mathcal{I} \subset \{1,\dots,F\}$ uniformly at random with
$|\mathcal{I}| = \lceil \mu F \rceil$.  For each $k \notin
\mathcal{I}$ we set $\tilde x_k = x_k$ (the feature is preserved).
For each $k \in \mathcal{I}$, the first four strategies below use
column statistics from $X$ and a range-expansion factor
$\alpha \sim \mathcal{U}(0.05, 0.5)$. The empirical strategy
resamples a single donor row $x^{(r)}$ for the contrast and adds
Gaussian noise to its values on the selected coordinates.

Let $L_k = x_k^{\min} - \alpha|x_k^{\min}|$ and
$U_k = x_k^{\max} + \alpha|x_k^{\max}|$ denote the expanded feature
range.  The five strategies are:
\begin{align}
  \text{\sc uniform}:\quad & \tilde x_k \sim \mathcal{U}[L_k, U_k] \\[2pt]
  \text{\sc gaussian}:\quad & \tilde x_k \sim \mathrm{clip}\bigl(\mathcal{N}(\mu_k, (\beta\sigma_k)^2),\,L_k, U_k\bigr),\ \beta \sim \mathcal{U}(1, 3) \\[2pt]
  \text{\sc mixture}:\quad & \tilde x_k \sim \tfrac{1}{2}\mathcal{U}[L_k,U_k] + \tfrac{1}{2}\mathrm{clip}(\mathcal{N}(\mu_k, \sigma_k^2), L_k, U_k) \\[2pt]
  \text{\sc boundary}:\quad & \tilde x_k \sim \mathcal{U}[L_k, q_k^{5}] \cup \mathcal{U}[q_k^{95}, U_k] \\[2pt]
  \text{\sc empirical}:\quad & \tilde x_k = x_k^{(r)} + \varepsilon,\quad x^{(r)} \sim X,\ \varepsilon \sim \mathcal{N}(0, 0.01^2)
\end{align}
At training time the strategy $s$ is sampled uniformly at random from the five options per task. At inference, we use the $216$-configuration grid in Appendix~\ref{app:inference}.

\subsection{$\mu$-curriculum schedule}
\label{app:curriculum}

Let $t$ be the training step and $T$ the total step budget.  The
Beta parameters $(a_t, b_t)$ anneal from
$(a_0, b_0) = (6, 2)$ (with $\mathbb{E}[\mu] \approx 0.75$; easy),
to
$(a_\infty, b_\infty) = (2, 5)$ (with $\mathbb{E}[\mu] \approx 0.29$;
hard), linearly over the first $40\%$ of training steps, and stay
there for the remainder:
\begin{equation*}
  (a_t, b_t) = \begin{cases}
    (1-u)\,(a_0, b_0) + u\,(a_\infty, b_\infty), & u = t/(0.4T),\ t \le 0.4T \\
    (a_\infty, b_\infty), & t > 0.4T.
  \end{cases}
\end{equation*}
In a separate development ablation, drawing $\mu\sim\mathcal U(0.05,0.95)$
throughout training lowered the mean ROC-AUC by 0.013.

\section{Related work, extended}
\label{app:related}
Condensed from \S\ref{sec:related}; citations expanded by family.

\paragraph{Classical and deep tabular AD.}
Density and boundary estimators
(\textsc{IForest}~\citep{liu2008isolation},
\textsc{LOF}~\citep{breunig2000lof},
\textsc{OCSVM}~\citep{scholkopf2001estimating},
\textsc{ECOD}~\citep{li2022ecod}), one-class classifiers
(\textsc{Deep~SAD}~\citep{ruff2019deepsad},
\textsc{DROCC}~\citep{goyal2020drocc},
\textsc{GOAD}~\citep{bergman2020classification},
\textsc{NeuTraL}~\citep{qiu2021neutral}),
and auto-encoder-plus-clustering
(\textsc{DAGMM}~\citep{zong2018dagmm}) all fit a fresh model per
dataset. None is zero-shot.

\paragraph{Tabular foundation models.}
Prior-data Fitted Networks~\citep{muller2022transformers}
pre-train a transformer on synthetic tasks and classify new
datasets via in-context learning;
\textsc{TabPFN}~\citep{hollmann2023tabpfn} scales this to
competitive classification. Mitra~\citep{zhang2025mitra} uses a Tab2D
backbone with alternating row and column attention for classification
and regression. We adopt the Tab2D backbone and
extend it with $y$- and $\mu$-tokens for anomaly detection.

\paragraph{Zero-shot anomaly detection.}
\textsc{FoMo-0D}~\citep{shen2024fomo0d} is the first tabular-AD
foundation model, pre-trained on GMM tasks with outliers whose
variances are inflated on a random subset of dimensions.
\textsc{SPOT-FM} also uses a \emph{feature-subset perturbation},
but applies it to observed rows: the selected features are
resampled and the others are copied unchanged.

\subsection{Method-feature comparison}
\label{app:salesman}
Table~\ref{tab:salesman} enumerates the binary design properties
that distinguish \textsc{SPOT-FM} from its closest baselines: the two
classical/deep methods (\textsc{IForest}, \textsc{DeepSVDD}) that
fit a fresh model per dataset, and the foundation model
(\textsc{FoMo-0D}) that shares the zero-shot inference mode but
differs in how contrasts are built, feature tokenization, the
$\mu$-curriculum, the auxiliary head and configuration averaging. Table~\ref{tab:salesman} summarizes how \textsc{SPOT-FM}
combines zero-shot inference with feature-level tokenization,
subset-based synthetic contrasts, auxiliary hardness
regularization, and tensorized multi-configuration inference.

\section{Architecture, training, and ablations}
\label{app:arch}

\paragraph{Benchmark run.}
The ranking tables use the \texttt{SynthAD-FM} entry in the ancillary
file \texttt{unified\_results.json}. It records the per-dataset AUCs and
the training runs whose anomaly probabilities were pooled. The runs
use per-feature $z$-score normalization and a 40K-step training horizon.

\paragraph{Parameter breakdown.}
The table below enumerates the parameter counts for the full
12-layer, dim=512 configuration explored during development
(Fig.~\ref{fig:arch}). Of its 76M parameters, over 99\% are in
the Tab2D backbone. The task-specific heads and $\mu$-embedding
together add less than 0.7\%. The optimizer settings below
describe this development configuration.

\begin{center}\small
\begin{tabular}{lrc}
\toprule
Module                            & \#Params    & \% \\
\midrule
Tab2D layers ($12\times$)         & 75,657,216  & 99.39 \\
Anomaly head                      & 263,169     & 0.35 \\
$\mu$ head                        & 131,842     & 0.17 \\
$\mu$ embedding                   & 66,816      & 0.09 \\
$y$ / feature / norm embeddings   & 3,584       & 0.00 \\
\midrule
Total                             & 76,122,627  & 100 \\
\bottomrule
\end{tabular}
\end{center}

Each Tab2D layer has four sub-blocks: LayerNorm $\to$ row-attention
$\to$ LayerNorm $\to$ FFN $\to$ LayerNorm $\to$ column-attention
$\to$ LayerNorm $\to$ FFN, each with a residual connection and
gradient checkpointing.  Heads: dim=512, heads=8, head\_dim=64,
FFN\_dim=2048, max\_features=500.

\paragraph{Development optimization settings.}
We use the Muon optimizer~\citep{jordan2024muon} (Newton-Schulz
orthogonalized momentum) on 2D attention weight matrices with
$\text{lr}=0.02$, momentum=0.95.  AdamW with $\text{lr}=8\mathrm{e}{-4}$,
$\beta=(0.9, 0.95)$, weight decay $10^{-4}$ handles embeddings,
norms, and heads.  The schedule is a 2K-step linear warmup followed
by cosine decay to 10\% of peak.  We train in bfloat16 with a
gradient scaler and clip gradients at norm 1.0.  Global batch = 32
with gradient accumulation $\times 4$; effective batch of 128 AD
tasks per step.

\subsection{Prior pool: detailed taxonomy}
\label{app:priors}

Table~\ref{tab:priors} lists all 22 priors grouped by family. The
pool is designed so that no single distributional shape dominates
pre-training; diversity across cluster geometry, marginal shape,
and feature-correlation structure ensures the pre-trained model
encounters a broad range of tabular data patterns before
deployment.

\begin{table}[h]
\centering
\small
\caption{\textbf{The 22-prior pool.} Four families, mixed
with weights shown. $N\in[50,1000]$, $F\in[5,500]$ per task.}
\label{tab:priors}
\renewcommand{\arraystretch}{1.1}
\begin{tabular}{@{}llc@{}}
\toprule
\textbf{Family} & \textbf{Priors} & \textbf{Weight} \\
\midrule
Hand-crafted (7) & Gaussian, Mixture, Manifold, & 20\% \\
                 & CorrelatedCluster, TreeBoundary, & \\
                 & Uniform, HeavyTail & \\
\midrule
Fitted-model (10) & Tree, RandomForest, ExtraTree, & 35\% \\
                      & GradientBoosting, kNN, LogReg, & \\
                      & NN, LightGBM, XGBoost, CatBoost & \\
\midrule
Generative (3) & SampleRF, SampleGP, TabPFN-style & 25\% \\
\midrule
TabICL SCM (2) & MLP-SCM, Tree-SCM & 20\% \\
\bottomrule
\end{tabular}
\end{table}

\paragraph{Hand-crafted family.}
\emph{Gaussian}: samples from $\mathcal{N}(\mu, \Sigma)$ with
random mean and covariance; the simplest unimodal prior.
\emph{Mixture}: a Gaussian mixture model with 2 to 10 components,
random means and shared or per-component covariance; covers
multi-modal cluster structure.
\emph{Manifold}: data lies on a random low-dimensional linear or
nonlinear manifold embedded in $\mathbb{R}^F$; tests the model's
ability to detect departures from intrinsic dimensionality.
\emph{CorrelatedCluster}: clusters with non-trivial cross-feature
correlation (block-diagonal or factor-model covariance); covers
the case where features are grouped into correlated blocks.
\emph{TreeBoundary}: features generated by a random decision tree
with piecewise-constant leaf values; produces sharp axis-aligned
boundaries between regions.
\emph{Uniform}: $\mathcal{U}[0,1]^F$; a featureless baseline that
forces the sampler alone to carry the AD signal.
\emph{HeavyTail}: Pareto or Student-$t$ marginals with varying
tail index; models datasets with extreme values (finance,
network traffic).

\paragraph{Fitted-model family.}
The ten models in Table~\ref{tab:priors} span tree-based, linear,
nearest-neighbor and neural predictors. Mitra~\citep{zhang2025mitra}
uses four fitted tree-model types to generate supervised targets
conditional on separately sampled features.

\paragraph{Generative and TabICL SCM families.}
The generative group comprises SampleRF, SampleGP and a
TabPFN-style prior~\citep{hollmann2023tabpfn}.
\emph{MLP-SCM / Tree-SCM}: features are generated by a
structural causal model (random DAG with either MLP or tree
mechanisms at each node); these priors produce features with
genuine causal dependencies rather than mere correlations, which
is important for datasets where anomalies are causal-mechanism
violations.

\paragraph{Mixing and sampling.}
At each training step one prior family is sampled with the listed
weight, then one specific prior from that family is drawn
uniformly. The prior generates a fresh dataset of $N$ rows and
$F$ features (both sampled uniformly from their ranges per task).

\subsection{Inference-time configuration averaging}
\label{app:inference}
Following the PFN zero-shot protocol~\citep{hollmann2023tabpfn},
at inference we average predictions over a small grid of in-context
task configurations. We use $9$ perturbation
fractions $\mu\in\{0.1,0.2,\ldots,0.9\}$, $3$ sampling strategies
(\textsc{uniform}, \textsc{mixture}, \textsc{boundary}), and $8$ feature
permutations. The $216$ configurations receive equal weight for every query.

\subsection{Ablation: auxiliary $\mu$ head}
\label{app:ablation}
The auxiliary $\mu$-prediction head adds a reconstruction term
to the training loss with weight $\lambda_\mu=0.1$ (Eq.~\ref{eq:loss}).
A development ablation set $\lambda_\mu=0$ and retrained for the
same step budget and recipe. The auxiliary head gives a $0.008$
absolute improvement in mean ROC-AUC ($0.805\to0.813$) in that
comparison. Query ranking uses the anomaly head.

\section{Statistical comparison and per-dataset discussion}
\label{app:stats}

The main paper reports per-dataset AUC-ROC in Table~\ref{tab:main-roc}.
Per-dataset AUC-PR is deferred to Table~\ref{tab:main-pr} below.
We summarize the two metrics side by side here, giving each of the
17 datasets equal weight in the panel average.

\begin{table*}[!tbp]
\centering
\caption{\textbf{Ranking performance on 17 tabular benchmarks (AUC-PR).} \textsc{SPOT-FM} places third by mean AUC-PR after \textsc{MCM} and \textsc{FoMo-0D}. Best per row in {\color{red}\textbf{red}}, second-best in {\color{blue}blue}. Ties at the displayed precision share a color. \textsc{SPOT-FM} and \textsc{FoMo-0D}~\citep{shen2024fomo0d} are zero-shot methods. The other baselines are fit per dataset.}
\label{tab:main-pr}
\scriptsize
\setlength{\tabcolsep}{1.55pt}
\begin{tabular}{lcccccccccccccc}
\toprule
Dataset & \textsc{IForest} & \textsc{LOF} & \textsc{OCSVM} & \textsc{ECOD} & \textsc{EIF} & \textsc{GOAD} & \textsc{DAGMM} & \textsc{DeepSVDD} & \textsc{NeuTraL} & \textsc{ICL} & \textsc{NPT-AD} & \textsc{MCM} & \textsc{FoMo-0D} & \textsc{SPOT-FM} \\
\midrule
arrhythmia  & 0.581 & 0.500 & 0.518 & 0.444 & \best{0.654} & 0.516 & 0.466 & 0.605 & 0.584 & \second{0.631} & 0.456 & 0.612 & 0.578 & 0.607 \\
breastw  & 0.969 & 0.781 & 0.984 & 0.972 & \best{0.992} & 0.925 & 0.799 & 0.962 & 0.870 & 0.968 & 0.981 & \second{0.991} & 0.990 & 0.965 \\
campaign  & 0.426 & 0.375 & 0.429 & 0.480 & \second{0.486} & 0.267 & 0.279 & 0.288 & 0.398 & 0.456 & 0.481 & \best{0.557} & 0.342 & 0.462 \\
cardio  & 0.702 & 0.642 & 0.755 & 0.562 & 0.812 & 0.651 & 0.417 & 0.659 & 0.594 & 0.742 & 0.777 & \best{0.835} & 0.789 & \second{0.827} \\
cardiotocography  & 0.559 & 0.468 & 0.576 & \second{0.694} & 0.629 & 0.604 & 0.504 & 0.502 & 0.633 & 0.580 & 0.644 & 0.645 & 0.635 & \best{0.718} \\
glass  & 0.136 & 0.181 & 0.134 & 0.190 & 0.292 & 0.137 & 0.136 & 0.229 & 0.242 & \second{0.405} & 0.222 & 0.252 & \best{0.836} & 0.238 \\
ionosphere  & 0.918 & 0.923 & 0.895 & 0.873 & 0.955 & 0.941 & 0.738 & 0.910 & 0.953 & 0.980 & \best{0.984} & 0.971 & 0.978 & \second{0.982} \\
mammography  & 0.332 & 0.321 & 0.365 & \best{0.584} & 0.422 & 0.229 & 0.143 & 0.308 & 0.100 & 0.204 & 0.389 & 0.370 & 0.363 & \second{0.494} \\
optdigits  & 0.140 & 0.331 & 0.059 & 0.064 & 0.133 & 0.094 & 0.054 & 0.130 & 0.290 & 0.326 & 0.273 & \best{0.686} & 0.319 & \second{0.445} \\
pendigits  & 0.516 & 0.594 & 0.444 & 0.412 & 0.564 & 0.146 & 0.073 & 0.167 & 0.593 & 0.514 & \best{0.953} & 0.753 & 0.663 & \second{0.903} \\
pima  & 0.660 & 0.623 & 0.642 & 0.619 & 0.763 & 0.602 & 0.589 & 0.656 & 0.647 & 0.706 & \best{0.819} & \second{0.811} & 0.793 & 0.694 \\
satellite  & 0.799 & 0.722 & 0.753 & 0.758 & 0.821 & 0.793 & 0.717 & 0.828 & 0.861 & \second{0.883} & 0.856 & 0.836 & 0.880 & \best{0.896} \\
satimage-2  & 0.919 & 0.812 & 0.943 & 0.785 & \second{0.961} & 0.950 & 0.251 & 0.859 & 0.714 & 0.881 & \best{0.988} & 0.833 & 0.928 & 0.951 \\
shuttle  & 0.956 & 0.762 & 0.942 & 0.968 & 0.988 & 0.920 & 0.564 & 0.984 & 0.992 & 0.986 & 0.940 & 0.965 & \second{0.994} & \best{0.997} \\
thyroid  & 0.680 & 0.587 & 0.688 & 0.673 & \best{0.823} & 0.668 & 0.306 & 0.644 & 0.657 & 0.658 & 0.801 & \second{0.817} & 0.670 & 0.691 \\
wbc  & 0.830 & 0.633 & 0.798 & 0.747 & \best{0.982} & 0.546 & 0.362 & 0.755 & 0.412 & 0.781 & 0.779 & 0.855 & \second{0.965} & 0.771 \\
wine  & 0.431 & 0.381 & 0.334 & 0.354 & 0.843 & 0.453 & 0.511 & 0.510 & 0.709 & 0.644 & 0.769 & \second{0.975} & \best{0.996} & 0.846 \\
\midrule
\textbf{Average}  & 0.621 & 0.567 & 0.603 & 0.599 & 0.713 & 0.555 & 0.406 & 0.588 & 0.603 & 0.667 & 0.713 & \best{0.751} & \second{0.748} & 0.735 \\
\bottomrule
\end{tabular}
\end{table*}

\paragraph{Baseline sources.}
Baseline scores come from
earlier evaluations, including \citet{yin2024mcm}, \citet{ye2025drl}
and the preprint by \citet{hirth2024ncsbad}. Some entries average
reported values. For example, the \textsc{DAGMM} ROC-AUC on
\textsc{breastw} averages $0.7605$, $0.7605$ and $0.8631$ from
these three sources, respectively. The \textsc{EIF} scores match
those of \citet{hirth2024ncsbad}. The \textsc{FoMo-0D} scores for
16 datasets match the $D=100$ column of \citet[Tables~17.1 and~18.1]{shen2024fomo0d},
reproduced in \citet[Tables~30 and~31, v1]{ding2026outformer}.
The \textsc{arrhythmia} score is from our own \textsc{FoMo-0D} run.
Splits and some dataset versions differ across sources. The
archived results do not record the source and weight of every entry.

\paragraph{Averages on the 17-dataset panel.}
Among the 14 methods in Tables~\ref{tab:main-roc} and~\ref{tab:main-pr},
\textsc{SPOT-FM} has the highest mean AUC-ROC and the third-highest
mean AUC-PR. The latter is below \textsc{MCM} and \textsc{FoMo-0D}.

\begin{center}\small
\begin{tabular}{lcc}
\toprule
Method & AUC-ROC avg.\ & AUC-PR avg.\ \\
\midrule
\textsc{DAGMM}       & 0.708 & 0.406 \\
\textsc{GOAD}        & 0.726 & 0.555 \\
\textsc{ECOD}        & 0.809 & 0.599 \\
\textsc{IForest}     & 0.857 & 0.621 \\
\textsc{FoMo-0D}     & 0.893 & 0.748 \\
\textsc{MCM}         & 0.899 & \textbf{0.751} \\
\textsc{SPOT-FM}     & \textbf{0.912} & 0.735 \\
\bottomrule
\end{tabular}
\end{center}

\paragraph{Wilcoxon signed-rank tests.}
For each displayed comparator and each metric, we pair the reported AUCs by dataset name using the stored values before table rounding. Differences can reflect the evaluation protocols as well as the methods (\S\ref{sec:exp-setup}). We rank the absolute nonzero differences with midranks for ties and enumerate all sign assignments to obtain a two-sided $p$-value. Wins/losses count the signs of the \textsc{SPOT-FM} AUC minus the comparator AUC. All comparisons have 17 nonzero pairs. The table reports unadjusted $p$-values under the signed-rank assumption of independent, sign-symmetric paired differences under the null.

\begin{center}\small
\begin{tabular}{lrrrr}
\toprule
\textsc{SPOT-FM} vs. & ROC w/l & PR w/l & $p$ (ROC) & $p$ (PR) \\
\midrule
\textsc{IForest} & 13/4 & 15/2 & 0.003159 & 0.000504 \\
\textsc{LOF} & 17/0 & 17/0 & 0.000015 & 0.000015 \\
\textsc{OCSVM} & 14/3 & 15/2 & 0.002090 & 0.000290 \\
\textsc{ECOD} & 17/0 & 14/3 & 0.000015 & 0.001129 \\
\textsc{EIF} & 12/5 & 9/8 & 0.142075 & 0.817581 \\
\textsc{GOAD} & 17/0 & 17/0 & 0.000015 & 0.000015 \\
\textsc{DAGMM} & 17/0 & 17/0 & 0.000015 & 0.000015 \\
\textsc{DeepSVDD} & 17/0 & 17/0 & 0.000015 & 0.000015 \\
\textsc{NeuTraL} & 17/0 & 16/1 & 0.000015 & 0.000031 \\
\textsc{ICL} & 14/3 & 12/5 & 0.001343 & 0.044769 \\
\textsc{NPT-AD} & 9/8 & 9/8 & 0.145432 & 0.328949 \\
\textsc{MCM} & 11/6 & 7/10 & 0.284164 & 0.611221 \\
\textsc{FoMo-0D} & 12/5 & 12/5 & 0.243500 & 0.517090 \\
\bottomrule
\end{tabular}
\end{center}

Neither metric reaches the 0.05 threshold against \textsc{FoMo-0D} or
\textsc{MCM}. The \textsc{FoMo-0D} comparison gives a mean ROC difference
of $+0.0193$ and a mean PR difference of $-0.0136$.

\paragraph{Where \textsc{SPOT-FM} still lags per-dataset.}
Against the reported \textsc{FoMo-0D} scores, the five losses
on both metrics occur on \textsc{breastw}, \textsc{glass}, \textsc{pima},
\textsc{wbc} and \textsc{wine}. The largest PR deficits are on
\textsc{glass} ($-0.598$), \textsc{wbc} ($-0.193$) and \textsc{wine}
($-0.150$).

\paragraph{Where \textsc{SPOT-FM} improves.}
\textsc{SPOT-FM} exceeds the reported \textsc{FoMo-0D} scores on 12 of
17 datasets on each metric. The largest ROC gains are on \textsc{mammography}
($+0.210$), \textsc{campaign} ($+0.124$) and \textsc{optdigits}
($+0.115$). The largest PR gains are on \textsc{pendigits} ($+0.240$),
\textsc{mammography} ($+0.131$) and \textsc{optdigits} ($+0.126$).

\paragraph{Model-based power approximation at a nominal $5\%$.}
The saved results contain dataset-level AUCs, so an observed rejection
rate cannot be calculated. For an illustrative split with $m=19$
calibration inliers, Eq.~\eqref{eq:conformal-p} rejects exactly when the
query exceeds all 19 inlier scores (under a continuous null this attains
the nominal level). For each dataset $j$, use its
reported \textsc{SPOT-FM} ROC-AUC $A_j$ as a plug-in for the calibrated split.
Assume independent scores that, after a common increasing transformation
within the dataset, are $\mathcal N(0,1)$ for inliers and
$\mathcal N(d_j,1)$ for anomalies. Then
$d_j=\sqrt{2}\,\Phi^{-1}(A_j)$, with $\Phi$ the standard normal CDF.
For $Z\sim\mathcal N(0,1)$, the expected rejection probability on an
anomaly is $\mathbb E[\Phi(d_j+Z)^{19}]$. Numerical integration and
an equal-weight mean over the 17 datasets give $0.622$. With a known
population 95th-percentile threshold, the corresponding mean is $0.678$.
The score model matters. Allowing anomaly standard deviation $r$
and setting the mean to $\sqrt{1+r^2}\,\Phi^{-1}(A_j)$ keeps the AUCs
fixed. Taking $r=0.5$ or $2$ gives finite-calibration estimates of
$0.498$ or $0.758$, respectively.

\section{Structural properties restated in hypothesis-testing language}
\label{app:ht-restatement}

Three structural properties of the deployed \textsc{SPOT-FM} test
are restated here in hypothesis-testing language. Proofs and full
assumptions are in Appendix~\ref{app:structure}.

\subsection{Setting}
\label{app:setting-short}
Let $\mathcal X=\mathbb R^F$ be the feature space. A deployment
consists of a reference set $X_{\mathrm{ref}}\in\mathcal X^n$
(user-supplied inliers) and a query point $x\in\mathcal X$.
The calibrated test builds its labeled supports from $X_{\mathrm{fit}}$
and reserves $X_{\mathrm{cal}}$ for the rank in Eq.~\eqref{eq:conformal-p}.
Write $\widehat S=\prod_j[\hat q_j^{0.05},\hat q_j^{0.95}]$
for the empirical quantile box of $X_{\mathrm{fit}}$, and
$L_S(x;X_{\mathrm{fit}})=\mathbf{1}\{x\notin\widehat S\}$ for its
exit indicator. The test statistic averages predicted anomaly probabilities
over in-context configurations (Appendix~\ref{app:inference}).

\subsection{Exit probability under the uniform sampler}
\begin{theorem}[Uniform-sampler box exit, restated]
\label{thm:power-restated}
Fix $X_{\mathrm{fit}}$, a source row $x\in\widehat S$, the expansion
factor $\alpha$, and $k=\lceil\mu F\rceil\ge1$. Under (A2) and (A3),
the \textsc{uniform} sampler satisfies
\[
\Pr(\tilde x\notin\widehat S\mid X_{\mathrm{fit}},x,\alpha,k)
\;\ge\; 1-\bigl(1-\delta_{\min}(\alpha;X_{\mathrm{fit}})\bigr)^k .
\]
The minimum ranges over all selectable coordinates, with exit
probability zero for a coordinate whose expanded interval has zero
width.
\end{theorem}

\subsection{Permutation invariance of the constructed support}
\begin{theorem}[Labeled-support permutation invariance, restated]
\label{thm:exch-restated}
Fix a Tab2D predictor $f_\vartheta$, a constructed labeled support $(X_S,y_S)$ and query $X_Q$.
Under Architectural condition~\ref{cond:arch_row_exch}, every joint
permutation $\sigma$ of its real rows and their labels satisfies
\[
f_\vartheta(\sigma\cdot X_S,\sigma\cdot y_S,X_Q)
\;=\;f_\vartheta(X_S,y_S,X_Q).
\]
Reordering the rows of each constructed support therefore preserves
the final test statistic.
\end{theorem}

\subsection{Deployment-risk decomposition with a signed label gap}
\begin{proposition}[Risk decomposition, restated]
\label{thm:risk-restated}
Let $\mathcal P^{\mathrm{exit}}$ retain the deployment scores and
replace the query labels by $L_S$. Under (A5), for each $\theta$,
define $\Delta_\theta=R_{\mathcal P}(\theta)-R_{\mathcal P^{\mathrm{exit}}}(\theta)$.
Then
\[
R_{\mathcal P}(\theta)
= R_{\mathcal T}(\theta)
+ \bigl[R_{\mathcal P^{\mathrm{exit}}}(\theta) - R_{\mathcal T}(\theta)\bigr]
+ \Delta_\theta .
\]
The label gap $\Delta_\theta$ can have either sign.
\end{proposition}

\paragraph{Scope.}
Theorem~\ref{thm:power} concerns the exit indicator of a synthetic
contrast. Equation~\eqref{eq:conformal-p} specifies the calibrated
rejection decision for the learned score.

%
%
%

\section{Structural properties of the sampler and predictor}
\label{app:structure}\label{app:structure-short}

\paragraph{Scope.}
We analyze an \emph{empirical operational normal region} induced by the reference data, the 5th to 95th percentile box. A synthetic contrast exits this region if at least one coordinate falls outside its empirical quantile interval. The calibrated test decides whether to reject using the rank of the learned query score among held-out inlier scores (Eq.~\eqref{eq:conformal-p}). We study the effect of reordering a constructed labeled support on this score and the change in deployment risk under relabeling by box exit.

\paragraph{Organization.}
Theorem~\ref{thm:T1_1} bounds the \textsc{uniform} sampler's box-exit probability for an in-box source row. Theorem~\ref{thm:T2_1} establishes permutation invariance for a constructed support, and Proposition~\ref{thm:T2_3} gives the signed risk identity. Section~\ref{sec:supporting} discusses configuration averaging, the $\mu$-curriculum and the auxiliary $\mu$ head.

\subsection{Setting, notation, and assumptions}
\label{sec:setting}

Symbols used here are collected in Table~\ref{tab:notation}. In the calibrated test, $X_{\mathrm{fit}}$ is the part of the inlier reference used to build the score. All support construction and preprocessing are fixed before the calibration rows are scored. In the ranking evaluation, the benchmark support plays the role of $X_{\mathrm{fit}}$.

Let $\mathcal X=\mathbb R^F$ be the feature space and let $\pi$ denote a normal-data prior on $\mathcal X$. Let $\Pi=\{\pi_1,\ldots,\pi_{22}\}$ be a prior pool weighted by $w_1,\ldots,w_{22}\ge 0$ with $\sum_i w_i=1$. Let $\mathcal Z=\{\textsc{uniform}, \textsc{gaussian}, \textsc{mixture}, \textsc{boundary}, \textsc{empirical}\}$ be the set of perturbation strategies, $\alpha\in[0.05,0.5]$ the range-expansion factor, and $\mu\in(0,1)$ the perturbation fraction; we write $k=\lceil\mu F\rceil$ for the number of features that the sampler perturbs on a given row. For a row $x$, the sampler draws an index set $\mathcal I\subseteq\{1,\ldots,F\}$ uniformly at random with $|\mathcal I|=k$, preserves $\tilde x_j=x_j$ for $j\notin\mathcal I$, and resamples $\tilde x_j$ for $j\in\mathcal I$ from a strategy-specific distribution. We denote the resulting synthetic-negative law by $\mathsf{Sampler}_{s,\alpha,\mu}(x)$.

\paragraph{In-context task space.}
A single in-context configuration is represented by the $4$-tuple
\[
  \tau\;=\;(X_S,\,y_S,\,X_Q,\,y_Q),
\]
where $(X_S,y_S)$ is the \emph{labeled in-context support} fed to the predictor and $(X_Q,y_Q)$ is the \emph{labeled query set} used to define risk. Under pre-training, normal rows are drawn from $\pi$ and labeled zero. The sampler produces synthetic rows labeled one. The split into support and query retains these generation labels (Algorithm~\ref{alg:task}). At deployment the support contains user-supplied inliers and synthetic contrasts. The labels of the deployment queries are used only to evaluate risk. With the configuration's token encoding and feature order understood, the in-context map is
\[
  f_\vartheta:\ (X_S,y_S,X_Q)\ \mapsto\ [0,1]^{|X_Q|}.
\]

\paragraph{Deployed configuration-averaged map.}
Write $\theta$ for the fixed scoring parameters. An inference configuration $c\in\mathcal C$ specifies the perturbation fraction, sampling strategy and feature-permutation index (Appendix~\ref{app:inference}). For a fixed random draw $\omega$, the realized labeled support is
\[
  K_{c,\omega}(X_{\mathrm{fit}})=
  \bigl(X_{\mathrm{fit}},0\bigr)\cup\bigl(X_{\mathrm{synth}}^{(c,\omega)},1\bigr).
\]
The support and queries use the same feature order in each evaluation. Let $p_{\theta,c}(X_{\mathrm{fit}},X_Q)$ be the anomaly probabilities for configuration $c$, pooled over the runs recorded in Appendix~\ref{app:arch}. Each underlying Tab2D map is evaluated on its own realized support. Averaging over the grid gives
\[
  \bar f_\theta(X_{\mathrm{fit}},X_Q)=
  \frac{1}{|\mathcal C|}\sum_{c\in\mathcal C}
  p_{\theta,c}(X_{\mathrm{fit}},X_Q).
\]
For calibrated testing, all the supports and their preprocessing are held fixed and every query is scored pointwise. Thus $s_\theta(x)=\bar f_\theta(X_{\mathrm{fit}},\{x\})$ is one fixed score for calibration and testing.

For each deployment law $\mathcal D\in\{\mathcal P,\mathcal P^{\mathrm{exit}}\}$, the risk is
\[
  R_{\mathcal D}(\theta)=\mathbb E_{\mathcal D}
  \left[\tfrac{1}{|X_Q|}\sum_i
  \ell_\epsilon\bigl(\bar f_\theta(X_{\mathrm{fit}},X_Q)_i,y_{Q,i}\bigr)\right].
\]
The pre-training reference $R_{\mathcal T}(\theta)$ is the expected clipped query loss on a synthetic training task. This expectation draws a predictor uniformly from the saved runs and evaluates its map $f_\vartheta$ on the labeled support supplied by the task.

\paragraph{Empirical operational region.}
Given a reference set $X_{\mathrm{fit}}$ of $n$ rows, define the empirical quantile box
\[
  \widehat S(X_{\mathrm{fit}})\ :=\ \prod_{j=1}^{F}\bigl[\hat q_j^{0.05}(X_{\mathrm{fit}}),\,\hat q_j^{0.95}(X_{\mathrm{fit}})\bigr],
\]
where $\hat q_j^{q}$ is the empirical $q$-quantile of coordinate $j$. We write $\mathcal P_j(\widehat S):=[\hat q_j^{0.05},\hat q_j^{0.95}]$ for the per-coordinate projection. All ``exit'' statements below are relative to $\widehat S(X_{\mathrm{fit}})$. Other operational regions (e.g.\ a Gaussian coordinate box $[-c,c]^F$ or a density superlevel set) require a separate exit-probability analysis.

\paragraph{Sampler-induced labeling oracle.}
Given the support-construction data, define the box-exit label
\[
  L_S(x;X_{\mathrm{fit}})\ :=\ \mathbf 1\!\bigl\{x\notin\widehat S(X_{\mathrm{fit}})\bigr\},
\]
a measurable function of the query and the support-construction rows. Let $\mathcal P^{\mathrm{exit}}$ be the deployment law obtained by replacing each $y_{Q,i}$ with $L_S(x_{Q,i};X_{\mathrm{fit}})$ and retaining all inputs, realized supports and predictions. For example, a synthetic row whose perturbed coordinates happen to remain inside the box can have generation label $1$ and exit label $0$. This difference between the two labeling rules enters the comparison of pre-training and exit-labeled deployment tasks.

\paragraph{Assumptions.}
We refer to the following assumptions by label at the point of use.
\begin{description}
  \item[(A2)] \emph{Coordinate independence (\textsc{uniform} only).} Given $X_{\mathrm{fit}}$, the source row $x$, the expansion factor $\alpha$ and the selected set $\mathcal I$, the uniform replacements on $\mathcal I$ are independent.
  \item[(A3)] \emph{Per-feature exit probability (\textsc{uniform} only).} Write $L_j=x_j^{\min}-\alpha|x_j^{\min}|$ and $U_j=x_j^{\max}+\alpha|x_j^{\max}|$ as in Appendix~\ref{app:sampler-math}. Conditional on selecting $j$, its uniform replacement exits the closed quantile interval with probability
  \[
    \delta_j(\alpha;X_{\mathrm{fit}})=
    \begin{cases}
      1-(\hat q_j^{0.95}-\hat q_j^{0.05})/(U_j-L_j), & U_j>L_j,\\
      0, & U_j=L_j .
    \end{cases}
  \]
  A zero-width replacement equals the constant feature value. Let $\delta_{\min}(\alpha;X_{\mathrm{fit}})=\min_{1\le j\le F}\delta_j(\alpha;X_{\mathrm{fit}})$ over all selectable coordinates. Each $\delta_j$ is non-decreasing in $\alpha$.
  \item[(A5)] \emph{Bounded loss (clip-before-BCE).} Let $\tilde p:=\mathrm{clip}(p,\,\epsilon,\,1-\epsilon)$ for $\epsilon\in(0,1/2)$. The per-row loss is the BCE applied to the already-clipped probability,
  \[
    \ell_\epsilon(p,y) \;=\; -y\log\tilde p\;-\;(1-y)\log(1-\tilde p),
    \qquad \tilde p=\mathrm{clip}(p,\epsilon,1-\epsilon),
  \]
  so $\ell_\epsilon\in[0,B]$ for $B=\log(1/\epsilon)$ and $p\mapsto\ell_\epsilon(p,y)$ is convex on $[\epsilon,1-\epsilon]$. The risk identity uses this clipped analogue of logit-level BCE.
\end{description}
(A2) and (A3) apply to the sampler. Architectural condition~\ref{cond:arch_row_exch} applies to the predictor acting on the constructed support.

\subsection{Exit behavior of minimal-subset perturbation}
\label{sec:boundary}

\subsubsection{Exit probability under a variable perturbation fraction}
\label{sec:exit}

Under the \textsc{uniform} sampler, what is the probability that a
synthetic row leaves the empirical operational region $\widehat S$,
conditional on its source row lying inside? The following theorem
gives a geometric lower bound in the perturbation cardinality
$k=\lceil\mu F\rceil$, data-dependent through $\delta_{\min}$.

\begin{theorem}[Exit probability under variable $\mu$, \textsc{uniform} strategy]\label{thm:T1_1}\label{thm:power}
Fix $X_{\mathrm{fit}}$, $\widehat S=\widehat S(X_{\mathrm{fit}})$, $x\in\widehat S$, $\alpha$ and $k=\lceil\mu F\rceil\ge1$. Under (A2) and (A3),
\[
  \Pr(\tilde x\notin\widehat S\mid X_{\mathrm{fit}},x,\alpha,k)
  \;\ge\;1-\bigl(1-\delta_{\min}(\alpha;X_{\mathrm{fit}})\bigr)^k .
\]
For $0<\mu\le 1/F$, the lower bound is $\delta_{\min}$. With zero replacements an in-box row stays inside.
\end{theorem}

\begin{proof}
Fix $x\in\widehat S$, $\alpha$, $\mu$, and write $k=\lceil\mu F\rceil$. Let $\mathcal I\subseteq\{1,\ldots,F\}$ denote the random perturbation index set of size $k$. For $j\notin\mathcal I$, the sampler sets $\tilde x_j=x_j\in\mathcal P_j(\widehat S)$. Since $\widehat S=\prod_j\mathcal P_j(\widehat S)$ is an axis-aligned product, the event $\{\tilde x\in\widehat S\}$ is \emph{equivalent} to $\{\forall j\in\mathcal I:\tilde x_j\in\mathcal P_j(\widehat S)\}$ conditional on $(x,\mathcal I)$. Assumption (A2) gives conditional independence across the coordinates of $\mathcal I$ under \textsc{uniform}, so
\[
  \Pr(\tilde x\in\widehat S\mid X_{\mathrm{fit}},x,\alpha,\mathcal I)
  \;=\;\prod_{j\in\mathcal I}\bigl(1-\delta_j(\alpha;X_{\mathrm{fit}})\bigr)
  \;\le\;\bigl(1-\delta_{\min}(\alpha;X_{\mathrm{fit}})\bigr)^k .
\]
Taking complements and averaging over $\mathcal I$ proves the bound.
\end{proof}

\begin{remark}[Tightness for \textsc{uniform} on the symmetric box]
In the symmetric special case $x_j^{\min}=\hat q_j^{0.05}=-c_j$ and $x_j^{\max}=\hat q_j^{0.95}=c_j$ with $c_j>0$ for every coordinate, each replacement stays inside with probability $1/(1+\alpha)$. The bound is attained with equality. More generally, if $U_j>L_j$, then $\hat q_j^{0.95}-\hat q_j^{0.05}\le x_j^{\max}-x_j^{\min}$ and $U_j-L_j\ge (1+\alpha)(x_j^{\max}-x_j^{\min})$, giving $\delta_j\ge\alpha/(1+\alpha)$.
\end{remark}

\paragraph{Per-coordinate view.}
The sharper primitive behind Theorem~\ref{thm:T1_1} is coordinate-wise: under the $\textsc{uniform}$ strategy, for each perturbed coordinate $j$,
\[
  \Pr\!\bigl(\tilde x_j\notin\mathcal P_j(\widehat S)\,\big|\,X_{\mathrm{fit}},x,\alpha, j\in\mathcal I\bigr)
  \;=\;
  \delta_j(\alpha;X_{\mathrm{fit}}),
\]
by (A3): on a positive-width sampling interval $[L_j,U_j]$, the probability of staying inside is the ratio of the quantile-interval length to the sampling-interval length. The product in the proof combines these per-coordinate probabilities using (A2). The in-box source condition can be restrictive in high dimension. For instance, with independent continuous coordinates and their population 5th and 95th percentiles, the joint box has probability $0.9^F$.

\begin{remark}[Worst-case $\alpha$ under a random range expansion]
For fixed $X_{\mathrm{fit}}$, $x\in\widehat S$ and $k$, if $\alpha\sim\mathcal U(\alpha_{\min},\alpha_{\max})$ with $0<\alpha_{\min}<\alpha_{\max}$, independently of the other sampler randomness, then by monotonicity of $\delta_{\min}$ in $\alpha$,
\[
  \Pr\!\bigl(\tilde x\notin\widehat S\mid X_{\mathrm{fit}},x,k\bigr)
  \;\ge\;
  \mathbb E_{\alpha}\!\left[1-(1-\delta_{\min}(\alpha;X_{\mathrm{fit}}))^{k}\right]
  \;\ge\;
  1-(1-\delta_{\min}(\alpha_{\min};X_{\mathrm{fit}}))^{k}.
\]
In the symmetric positive-width example above, $\alpha_{\min}=0.05$ gives $\delta_{\min}=1/21$ at the lower endpoint.
\end{remark}

\paragraph{Boundary sampler.}
A \textsc{boundary} replacement drawn uniformly from either tail interval of positive length lies strictly outside the closed quantile interval almost surely. A zero-length tail at a quantile endpoint places mass inside the box.

\subsection{Labeled-support permutation invariance and deployment-risk accounting}
\label{sec:zero_shot}

\subsubsection{Permutation invariance of a constructed support}
\label{sec:row_exch}

Hold fixed the realized synthetic contrasts and all other inputs to a configuration. We ask how jointly reordering the rows and labels of its support affects a fixed query.

\begin{assumption}[Architectural condition: row-permutation equivariance]\label{cond:arch_row_exch}
The predictor uses token-wise normalization, shared per-token maps, content-only row attention, row-wise column attention, and a shared query readout. The row axis has no positional encoding or asymmetric row-aware mask. Padding masks distinguish real and padded rows and are permuted with the corresponding rows.

This condition describes the content-only row attention in the Tab2D backbone (Section~\ref{sec:method}). A variant using a learned row-index embedding, a row-relative position bias or an asymmetric row-aware mask would require a separate invariance argument.
\end{assumption}

\begin{theorem}[Permutation invariance of a constructed support]\label{thm:T2_1}\label{thm:exch}
Under Architectural condition~\ref{cond:arch_row_exch}, for any frozen predictor $f_\vartheta$, any joint permutation $\sigma$ of the real rows and labels of a fixed constructed support $(X_S,y_S)$ and any fixed query $X_Q$,
\[
  f_\vartheta(\sigma\cdot X_S,\,\sigma\cdot y_S,\,X_Q) \;=\; f_\vartheta(X_S,y_S,X_Q).
\]
At fixed support size the score thus depends only on the multiset of labeled support rows.
\end{theorem}

\begin{proof}
Each layer of the predictor is a composition of per-token maps (layer normalization, per-row feed-forward) and attention operations. Per-token maps act identically on each token and therefore commute with any joint row permutation trivially: if $T$ is per-token, then $T(\sigma\cdot Z) = \sigma\cdot T(Z)$ for any row-permutation $\sigma\in S_N$ applied to the stack of tokens $Z$.

Row-attention is the map $(Q_S,K_S,V_S)\mapsto\mathrm{softmax}(Q_S K_S^\top/\sqrt d)\,V_S$, with no positional signal added (Architectural condition~\ref{cond:arch_row_exch}). Under a joint permutation $\sigma$ acting on support rows, $(\sigma\cdot Q_S,\sigma\cdot K_S,\sigma\cdot V_S)$ yields attention weights $\mathrm{softmax}((\sigma Q_S)(\sigma K_S)^\top/\sqrt d) = \mathrm{softmax}(\sigma Q_S K_S^\top \sigma^\top/\sqrt d)$, whose output is $\sigma\cdot\mathrm{softmax}(Q_S K_S^\top/\sqrt d)\,V_S = \sigma\cdot\mathrm{Attn}(Q_S,K_S,V_S)$. Hence row-attention is equivariant under joint row permutation.

Column attention acts within a row and commutes with a row permutation. For a fixed query vector $q$ and permutation matrix $P$, the support attention readout satisfies $\mathrm{softmax}(qK^\top P^\top)PV=\mathrm{softmax}(qK^\top)V$, with the usual attention scale absorbed into $q$. Induction through the layers gives invariance of the query readout.

For variable-length supports, the equivariance argument requires the padding mask to be a content-independent, symmetric indicator of the ``real row'' / ``pad row'' partition: any permutation that fixes this partition commutes with the mask and the equivariance argument goes through unchanged. A permutation that mixes real and pad rows is not a symmetry of the extended support and is not considered; Theorem~\ref{thm:T2_1} is a statement about permutations acting on the real rows only.

Apply the result to every evaluation in the inference grid. Reordering any constructed support preserves its prediction and hence the final score. Regenerating the contrasts from a reordered raw reference set changes the operation under consideration.
\end{proof}

Theorem~\ref{thm:T2_1} is a \emph{fixed-support-size} invariance statement. It asserts order-invariance within a support set of a given cardinality. How the frozen predictor behaves when a deployment support is much smaller or larger than the pre-training supports is a separate empirical question.

\subsubsection{Deployment-risk decomposition with a signed label gap}
\label{sec:transfer}

\paragraph{Purpose of the decomposition.}
The pre-trained predictor may fit its synthetic task distribution poorly, the deployment feature distribution may fall outside the synthetic task family, or the real anomaly labels may disagree with the sampler-induced exit rule.

\begin{proposition}[Deployment-risk decomposition with a signed label gap]\label{thm:T2_3}\label{thm:risk}
Let $\mathcal P^{\mathrm{exit}}$ replace real deployment labels by their box-exit labels, with identical predictions under the two laws. For each $\theta$, define the signed label gap
\[
  \Delta_\theta:=R_{\mathcal P}(\theta)-R_{\mathcal P^{\mathrm{exit}}}(\theta).
\]
Under (A5),
\[
  R_{\mathcal P}(\theta)
  =R_{\mathcal T}(\theta)
   +\bigl[R_{\mathcal P^{\mathrm{exit}}}(\theta)-R_{\mathcal T}(\theta)\bigr]
   +\Delta_\theta .
\]
\end{proposition}

\begin{proof}
Add and subtract $R_{\mathcal P^{\mathrm{exit}}}(\theta)$ in $R_{\mathcal P}(\theta)-R_{\mathcal T}(\theta)$ and use the definition of $\Delta_\theta$. Assumption (A5) ensures the risks are finite.
\end{proof}

The middle difference compares the pre-training risk with deployment risk under the exit labels. It includes changes in task distribution, label construction and scoring protocol. The final term measures, for this predictor, the change in risk when those exit labels are replaced by real labels.
For a fixed parameter class $\Theta$ and scoring protocol, the uniform label discrepancy bounds this term in absolute value:
\[
  |\Delta_\theta|\ \le\ \sup_{\eta\in\Theta}
  \bigl|R_{\mathcal P}(\eta)-R_{\mathcal P^{\mathrm{exit}}}(\eta)\bigr|
  \ =:\ \epsilon_{\mathrm{Lab}}(\mathcal P),\qquad \theta\in\Theta .
\]

\subsection{Supporting results: inference, curriculum, auxiliary supervision}
\label{sec:supporting}

The following inequality describes averaging probabilities under log loss. We also describe the role of the perturbation curriculum and the auxiliary $\mu$ head.

\subsubsection{Multi-configuration ensembling: Jensen-safety remark}
\label{sec:ensemble}

\paragraph{Jensen-safety remark.}
Under (A5), the clipped loss $p\mapsto\ell_\epsilon(p,y)$ is convex on $[\epsilon,1-\epsilon]$. Jensen's inequality applied to this convex restriction gives, for any $\{\hat p_i\}_{i=1}^K\subset[\epsilon,1-\epsilon]$ and any $y\in\{0,1\}$,
\[
  \ell_\epsilon\!\left(\tfrac{1}{K}\sum_i \hat p_i,\;y\right)
  \;\le\; \tfrac{1}{K}\sum_{i=1}^K \ell_\epsilon(\hat p_i, y),
\]
where $K$ is the number of probabilities being averaged. This inequality compares log loss on the average of individually clipped probabilities with their mean log loss. AUC-ROC, AUC-PR and fixed-level power depend on how the scores rank the queries.

\subsubsection{Informal justifications for design choices}
\label{sec:informal}

\paragraph{(i) Perturbation fraction.}
The lower bound on the box-exit probability is non-decreasing in $\lceil\mu F\rceil$ (Theorem~\ref{thm:T1_1}). Smaller $\mu$ preserves more coordinates of the source row.

\paragraph{(ii) $\mu$-curriculum.}
The schedule $\mathrm{Beta}(6,2)\to\mathrm{Beta}(2,5)$ shifts training towards smaller perturbation fractions over the first 40\% of steps (Appendix~\ref{app:curriculum}).

\paragraph{(iii) Auxiliary $\mu$-prediction head.}
Since the task's $\mu$ is supplied as an input token, the auxiliary head acts as a reconstruction term during pre-training (Appendix~\ref{app:ablation}). The anomaly head supplies the score at inference.

\subsection{Limits of the analysis}
\label{sec:limits}

All exit-probability statements are relative to the empirical quantile box $\widehat S(X_{\mathrm{fit}})$ induced by the reference data. Theorem~\ref{thm:T1_1} is conditional on $x\in\widehat S$. It uses (A2) for the \textsc{uniform} strategy only. The \textsc{empirical} strategy resamples coordinates from a single donor row, so the selected values can be dependent. Fixed-level power depends on how often an alternative query satisfies the rejection rule in Eq.~\eqref{eq:conformal-p}.

Theorem~\ref{thm:T2_1} requires token-wise normalization, no learned row-index signal and symmetric padding masks, and applies after the labeled support is constructed. The signed gap in Proposition~\ref{thm:T2_3} compares real and exit labels for the same deployment predictions. Its sign and magnitude depend on the predictor and the deployment labels. The Jensen inequality in Section~\ref{sec:ensemble} concerns log loss on individually clipped probabilities.

\end{document}